\documentclass[11pt]{article}
\PassOptionsToPackage{table}{xcolor}
\usepackage[preprint]{acl}
\usepackage{times,latexsym}
\usepackage[T1]{fontenc}
\usepackage[utf8]{inputenc}
\usepackage[protrusion=true,expansion=false]{microtype}
\usepackage{inconsolata,graphicx,booktabs,tabularx,array,amsmath,amssymb,placeins}
\usepackage[skins]{tcolorbox}
\hypersetup{pdftitle={Understanding the Recursive in Recursive Self-Improvement: Lessons from Automated Kernel Optimization},pdfsubject={Kernel search, policy transfer, and recursive policy inheritance},pdfauthor={Chenxu Zhang, Jianchao Tan, Jiayu Qin, Pingwei Sun, Zixu Jiang, Yuxuan Sun, Haolin Chu, Jiacheng Li, Qunchao Lin, Tao Zhang, Shipeng Bai, Chao Zhang, Kefeng Zhang, Yuchen Xie, Xunliang Cai}}
\title{Understanding the \textquotedblleft Recursive\textquotedblright{} in Recursive Self-Improvement:\\ Lessons from Automated Kernel Optimization}
\newcommand{\authsep}{\hspace{1.15em}}
\newcommand{\affmark}[1]{\textsuperscript{\rmfamily\mdseries #1}}
\author{%
  \mbox{Chenxu Zhang\affmark{1,2,*}}\authsep\mbox{Jianchao Tan\affmark{1,*}}\authsep\mbox{Jiayu Qin\affmark{1}}\authsep\mbox{Pingwei Sun\affmark{1}}\authsep\mbox{Zixu Jiang\affmark{1}}\\[2pt]
  \mbox{Yuxuan Sun\affmark{1}}\authsep\mbox{Haolin Chu\affmark{1}}\authsep\mbox{Jiacheng Li\affmark{1}}\authsep\mbox{Qunchao Lin\affmark{1}}\authsep\mbox{Tao Zhang\affmark{1}}\\[2pt]
  \mbox{Shipeng Bai\affmark{1}}\authsep\mbox{Chao Zhang\affmark{1}}\authsep\mbox{Kefeng Zhang\affmark{1}}\authsep\mbox{Yuchen Xie\affmark{1}}\authsep\mbox{Xunliang Cai\affmark{1}}
}
\newcommand{\paperAffiliations}{%
  \affmark{1}Meituan LongCat Team\qquad\affmark{2}Imperial College London%
}
\definecolor{abstractwash}{HTML}{F6F7F9}
\definecolor{figurerule}{HTML}{CBD3DE}
\definecolor{figureaccent}{HTML}{1B304D}
\definecolor{pale}{HTML}{EDF2F7}
\definecolor{tblhead}{RGB}{235,235,235}
\definecolor{tblstripe}{RGB}{245,245,247}
\definecolor{tblours}{RGB}{252,232,232}
\definecolor{tblctrl}{RGB}{240,237,247}
\newcolumntype{Y}{>{\centering\arraybackslash}X}
\newcolumntype{L}[1]{>{\raggedright\arraybackslash}p{#1}}
\newcommand{\tablelook}{%
  \setlength{\tabcolsep}{3.5pt}%
  \setlength{\arrayrulewidth}{0.45pt}%
  \setlength{\doublerulesep}{1pt}%
  \setlength{\aboverulesep}{0pt}%
  \setlength{\belowrulesep}{0pt}%
  \setlength{\heavyrulewidth}{0.8pt}%
  \setlength{\lightrulewidth}{0.45pt}%
  \renewcommand{\arraystretch}{1.20}%
  \arrayrulecolor{black!75}%
}
\newcommand{\tablefont}{\rmfamily\fontsize{10}{12}\selectfont}

\newcommand{\datatable}{\tablefont\tablelook}
\newcommand{\thcell}[1]{\renewcommand{\arraystretch}{1.05}\begin{tabular}{@{}c@{}}\rule{0pt}{2.35ex}#1\rule[-0.95ex]{0pt}{0pt}\end{tabular}}
\newcommand{\tblgroup}[2]{%
  \rowcolor{tblhead}\multicolumn{#1}{l}{\rule{0pt}{12pt}\textbf{#2}}\\
  \midrule[0.35pt]
}

\renewcommand{\topfraction}{.95}
\renewcommand{\textfraction}{.04}
\DeclareCaptionFont{figureaccent}{\color{figureaccent}}
\definecolor{citeblue}{HTML}{1E5AA8}
\definecolor{xrefborder}{HTML}{C94A4A}
\hypersetup{colorlinks=true,linkcolor=black,citecolor=citeblue,urlcolor=citeblue}
\newtcbox{\xrefpill}{enhanced,on line,arc=1.6pt,interior empty,frame empty,borderline={0.78pt}{0pt}{xrefborder},boxrule=0.78pt,boxsep=0pt,left=1.6pt,right=1.6pt,top=0.8pt,bottom=0.8pt,tcbox raise base}
\DeclareRobustCommand{\figref}[1]{\hyperref[#1]{\xrefpill{Figure~\ref*{#1}}}}
\DeclareRobustCommand{\figrefsub}[2]{\hyperref[#1]{\xrefpill{Figure~\ref*{#1}(#2)}}}
\DeclareRobustCommand{\tabref}[1]{\hyperref[#1]{\xrefpill{Table~\ref*{#1}}}}
\DeclareRobustCommand{\secref}[1]{\hyperref[#1]{\xrefpill{Section~\ref*{#1}}}}
\DeclareRobustCommand{\appref}[1]{\hyperref[#1]{\xrefpill{Appendix~\ref*{#1}}}}
\DeclareRobustCommand{\formularef}[1]{\hyperref[#1]{\xrefpill{formula~(\ref*{#1})}}}
\definecolor{LongCatGreen}{HTML}{29E154}
\definecolor{LongCatRule}{HTML}{24543D}
\colorlet{LongCatMint}{LongCatGreen!9!white}
\colorlet{LongCatInk}{LongCatGreen!45!black}
\definecolor{authorink}{HTML}{141E26}
\definecolor{affilink}{HTML}{3B4A58}
\definecolor{rqbg}{HTML}{EBEEF2}
\definecolor{rqframe}{HTML}{CCD5E0}
\definecolor{findingbg}{HTML}{F6F7F9}
\definecolor{findingframe}{HTML}{DCE2EA}
\definecolor{findingbar}{HTML}{1B304D}
\definecolor{findinghdr}{HTML}{1B304D}
\makeatletter
\newcommand{\printwidepapertitle}{%
  \begingroup
  \vspace*{-28pt}%
  \noindent\includegraphics[width=90pt]{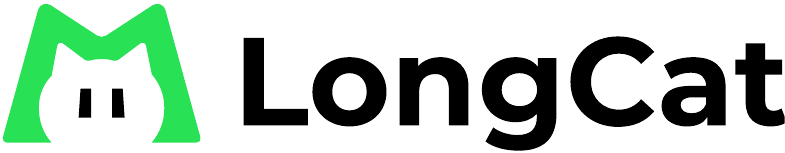}\par
  \vspace{9pt}%
  {\color{LongCatRule}\hrule height 1.25pt}%
  \vspace{7pt}%
  {\centering\sffamily\bfseries\fontsize{15.0}{18.8}\selectfont\color{authorink}\@title\par}%
  \vspace{7pt}%
  {\color{LongCatRule}\hrule height 1.25pt}%
  \vspace{8pt}%
  {\centering\sffamily\bfseries\fontsize{9.7}{12.8}\selectfont\color{authorink}\@author\par}%
  \vspace{4pt}%
  {\centering\rmfamily\fontsize{10.0}{12.0}\selectfont\color{black}\paperAffiliations\par}%
  \vspace{9pt}%
  \endgroup
}
\makeatother
\newcommand{\lcbullet}{\raisebox{-0.08ex}{\includegraphics[height=0.80em]{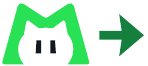}}}
\newcommand{\printappendixheader}{%
  \begingroup
  \vspace*{-6pt}%
  {\color{LongCatRule}\hrule height 1.25pt}%
  \vspace{8pt}%
  {\centering\sffamily\bfseries\fontsize{15.0}{18.8}\selectfont\color{authorink}Appendix\par}%
  \vspace{6pt}%
  \noindent\makebox[\linewidth][c]{%
    {\color{LongCatRule}\leaders\hrule height 0.95pt depth 0pt\hfill\kern0pt}%
    \hspace{10pt}\raisebox{-0.42\height}{\includegraphics[height=12.5pt]{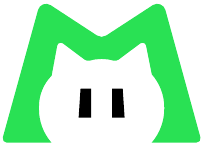}}\hspace{10pt}%
    {\color{LongCatRule}\leaders\hrule height 0.95pt depth 0pt\hfill\kern0pt}%
  }\par
  \vspace{11pt}%
  \endgroup
}
\renewenvironment{abstract}{%
  \begin{tcolorbox}[
    enhanced,
    frame hidden,
    colback=LongCatMint,
    arc=8pt,
    left=11pt,
    right=11pt,
    top=6.5pt,
    bottom=6.5pt,
    boxsep=0pt,
    before skip=0pt,
    after skip=0pt
  ]%
  {\centering\sffamily\bfseries\fontsize{10.5}{12.5}\selectfont\color{authorink}Abstract\par}%
  \vspace{3.5pt}%
  \fontsize{9}{11.1}\selectfont\color{authorink}\noindent\ignorespaces
}{%
  \end{tcolorbox}%
}
\newcommand{\rqcallout}[1]{%
  \begin{tcolorbox}[
    enhanced,
    colback=rqbg,
    colframe=rqframe,
    boxrule=0.6pt,
    arc=6pt,
    left=10pt,
    right=10pt,
    top=7.5pt,
    bottom=7.5pt,
    boxsep=0pt,
    before skip=6pt,
    after skip=6pt
  ]%
    \centering%
    {\rmfamily\bfseries\fontsize{9.6}{11.2}\selectfont\color{black}R{\fontsize{7.8}{11.2}\selectfont ESEARCH}\hspace{0.38em}Q{\fontsize{7.8}{11.2}\selectfont UESTION}\par}%
    \vspace{4pt}%
    {\rmfamily\itshape\fontsize{9.9}{12.6}\selectfont\color{authorink}#1\par}%
  \end{tcolorbox}%
}
\newenvironment{findinglist}{%
  \begin{list}{\lcbullet}{%
    \setlength{\topsep}{1pt}\setlength{\partopsep}{0pt}\setlength{\itemsep}{2.2pt}%
    \setlength{\parsep}{0pt}\setlength{\leftmargin}{1.85em}\setlength{\labelsep}{0.32em}\setlength{\labelwidth}{1.53em}}%
}{\end{list}}
\newcommand{\findingbox}[2]{%
  \begin{tcolorbox}[
    enhanced,
    colback=LongCatGreen!7!white,
    colframe=LongCatGreen!50!gray!38!white,
    boxrule=0.65pt,
    arc=6pt,
    left=7pt,
    right=7pt,
    top=5pt,
    bottom=5.5pt,
    toptitle=3.5pt,
    bottomtitle=3.5pt,
    lefttitle=7.5pt,
    righttitle=7.5pt,
    boxsep=0pt,
    before skip=7pt,
    after skip=6pt,
    colbacktitle=LongCatGreen!16!white,
    coltitle=authorink,
    titlerule=0.45pt,
    titlerule style={LongCatGreen!45!gray!28!white},
    fonttitle=\sffamily\bfseries\fontsize{9.5}{11}\selectfont,
    title={#1}
  ]%
    {\normalsize #2\par}%
  \end{tcolorbox}%
}
\let\originalthebibliography\thebibliography
\renewcommand{\thebibliography}[1]{\originalthebibliography{#1}\setlength{\itemsep}{0pt}\setlength{\parsep}{0pt}}
\begin{document}
\raggedbottom
\onecolumn
\enlargethispage{12pt}
\printwidepapertitle
\begingroup
\renewcommand{\thefootnote}{*}%
\footnotetext[0]{Corresponding authors: \href{mailto:cz3625@ic.ac.uk}{cz3625@ic.ac.uk}, \href{mailto:tanjianchao02@meituan.com}{tanjianchao02@meituan.com}}%
\endgroup
\begin{abstract}
Coding agents plateau in local optima during kernel optimization because successive edits tune around an unchanged hardware bottleneck. Recursive self-improvement asks whether execution experience can improve not only the target kernel, but also the optimizer guiding future searches---and help construct stronger successor optimizers. We introduce \textbf{RSI-Kernel}, a two-loop AI accelerator kernel optimization framework decoupling the accepted kernel, structured mechanism evidence, and conditional search policy: its inner loop runs evidence-guided refinement, while its outer loop distills reusable rules and initializes successor updates from learned parent policies.
\begin{list}{\lcbullet}{\leftmargin=2.25em\labelwidth=1.80em\labelsep=0.40em\itemsep=2.0pt\topsep=3.5pt\parsep=0pt\partopsep=0pt}
\item \textbf{Equal-budget effectiveness.} Charging policy learning upfront ($\approx$16M tokens), RSI-Kernel beats strong coding agents on QuantMatmul (\textbf{+3.01} benchmark points over persistent Codex CLI, \textbf{+4.07} over native \texttt{/goal}) and lifts a held-out fused add--norm--quant operator by \textbf{+4.27 points} over an unlearned policy.
\item \textbf{Long-horizon breakthroughs.} Scaling search to 500 versions on blockwise 4-bit weight matmul uncovers 15 late promotions beyond v64 (\textbf{+10.19 points}; \textbf{2.42--2.60$\times$} geometric-mean speedup), while explicit rules cut plateau-escape cost by \textbf{6$\times$}.
\item \textbf{Recursive inheritance \& real-workload kernels.} In a fully measured DepthwiseConv2D run, inheriting a learned parent beats rewriting from scratch under identical feedback (\textbf{+0.60 pts}, \textbf{10\% fewer} tokens); on Kimi Delta Attention (KDA) kernels under real serving workloads, segment-parallel recurrence, block-solve decomposition, and on-chip reuse accelerate the standalone operator by \textbf{1.53$\times$} and full-model KDA core by \textbf{1.41--1.51$\times$}.
\end{list}
\end{abstract}
\vspace{12pt}
\noindent\begin{minipage}{\textwidth}
\captionsetup{type=figure}%
\centering\includegraphics[width=\linewidth]{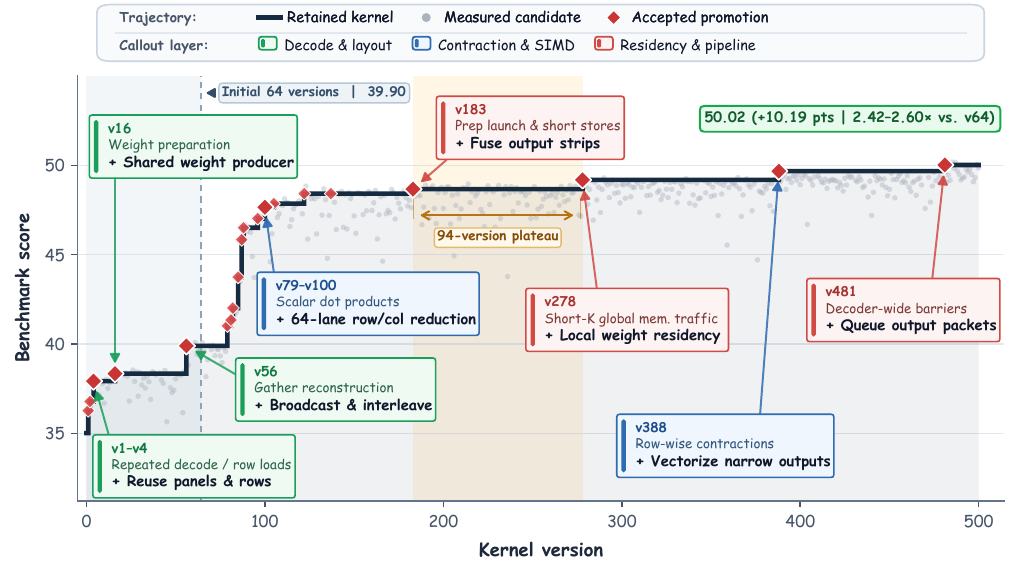}
\vspace{1pt}
\caption{\textbf{Extended search discovers structural breakthroughs beyond the initial budget.} Complete 500-version 4-bit weight matmul trajectory under learned policy $P_1$. The step curve tracks the retained kernel's score, faint dots mark measured candidates, and diamond markers highlight 20 accepted promotions (15 beyond v64). Color-coded callouts pair diagnosed bottlenecks with accepted structural edits across decoding/layout (green), contraction/SIMD (blue), and residency/pipelining (red); late breakthroughs at v278, v388, and v481 yield a +10.19-point gain (2.42--2.60$\times$ speedup) over v64 (\figref{fig:q4-late-inputs}).}
\label{fig:horizon}
\end{minipage}
\clearpage
\twocolumn
\section{Introduction}
Automated kernel optimization is an open-ended systems discovery problem: functional correctness is only the starting point, whereas high performance requires navigating a hardware-dependent space of tiling, memory residency, synchronization, and scheduling. Although strong coding agents make rapid initial gains, they routinely plateau in local optima far below hardware potential. A central cause is structural inertia: once an agent commits to a convenient skeleton, subsequent edits tune tile sizes or buffers while leaving the dominant bottleneck intact---reloading an operand, synchronizing too coarsely, or paying an expensive gather.

Escaping such plateaus requires turning execution traces into actionable search decisions. \figref{fig:horizon} illustrates this on blockwise 4-bit weight dequantization matmul (4-bit weight matmul) over 500 versions under a learned policy: 20 structural changes pass verification, 15 beyond v64. After a 94-version plateau, v278 eliminates global-memory staging via on-chip weight residency across row groups; promotions at v388 and v481 vectorize narrow outputs and pipeline adjacent packets, achieving a 2.42--2.60$\times$ speedup (+10.19 benchmark points) over v64.

\rqcallout{Can optimization experience not only produce faster kernels, but also improve the optimizer that selects future experiments---and in turn help that learned optimizer construct a stronger successor?}

To answer this question, we introduce RSI-Kernel, a two-loop AI accelerator kernel optimization framework that keeps evolving code, diagnostic execution evidence, and reusable search strategy cleanly separated (\secref{sec:method}). Inside a search, the inner loop pairs hardware feedback with evidence-guided replanning to resolve diagnosed bottlenecks. Across searches, the outer loop distills completed traces into reusable conditional rules; once frozen, a learned policy guides searches on unseen operators and initializes the next policy update---operationalizing the ``recursive'' in recursive self-improvement.

We evaluate RSI-Kernel on a dedicated AI accelerator platform across equal-budget efficiency, extended-budget breakthroughs, recursive policy inheritance, and a real-world attention kernel case study. Under matched budgets charging full policy learning upfront, RSI-Kernel outperforms persistent Codex CLI and native \texttt{/goal}, with ablations confirming gains from both learned policies and structured state (\secref{sec:transfer}). Extending search horizons breaks long plateaus for a 2.42--2.60$\times$ speedup over v64 on 4-bit weight matmul while explicit rules cut plateau-escape discovery cost by 6$\times$ (\secref{sec:additional-budget}). On held-out DepthwiseConv2D, inheriting a learned parent beats rewriting from scratch under identical feedback in both score and token spend (\secref{sec:inheritance}). Applying the inner loop to Kimi Delta Attention (KDA) kernels under real serving workloads accelerates the standalone operator by 1.53$\times$ and the full-model KDA core by 1.41--1.51$\times$ via segment-parallel recurrence, block-solve decomposition, and on-chip reuse (\secref{sec:kda-case}).

Recent systems improve kernel agents via execution feedback, meta-prompt refinement, and dynamic team restructuring~\citep{wiedemann2026kernelfoundry,cao2026eat}; RSI-Kernel complements them by linking equal-budget search gains and long-horizon breakthroughs to a controlled test of cross-generation policy inheritance. Our contributions are threefold:
\begin{list}{{\color{figureaccent}\raisebox{0.15ex}{$\scriptstyle\bullet$}}}{%
  \setlength{\topsep}{2.5pt}\setlength{\partopsep}{0pt}\setlength{\itemsep}{2pt}%
  \setlength{\parsep}{0pt}\setlength{\leftmargin}{1.1em}\setlength{\labelsep}{0.45em}\setlength{\labelwidth}{0.5em}}
\item \textbf{Decoupled two-loop architecture.} RSI-Kernel separates kernel state, structured mechanism evidence, and frozen conditional policies so search experience transfers across iterations and unseen operators.
\item \textbf{Operational recursive policy inheritance.} A controlled successor protocol holds new feedback and updater compute fixed to isolate cross-generation inheritance on held-out operators.
\item \textbf{End-to-end accelerator benchmark and real-workload validation.} Equal-budget comparisons, 500-version breakthrough analyses, and a real-workload KDA kernel case study confirm practical impact.
\end{list}

\section{Methodology}
\label{sec:method}

\subsection{Problem Setup}
\label{sec:problem-setup}
Open-ended AI accelerator kernel optimization specifies an operator's computation, reference implementation, input shapes, FP64 numerical correctness checks, and hardware performance metric---the composite benchmark score measured on the target AI accelerator. Starting from a verified seed kernel, an optimizer operates within a finite token budget $B$ to produce an executable native accelerator C++ kernel that passes every numerical check while maximizing measured hardware score. Reaching high utilization requires sequential structural redesigns as the dominant bottleneck shifts from scalar decoding to on-chip residency, compute layout, and cross-unit pipelining; unstructured single-session agents stall because per-shape diagnostics fade from context while their search strategy stays fixed.

\begin{figure*}[!t]
\centering
\includegraphics[width=\textwidth]{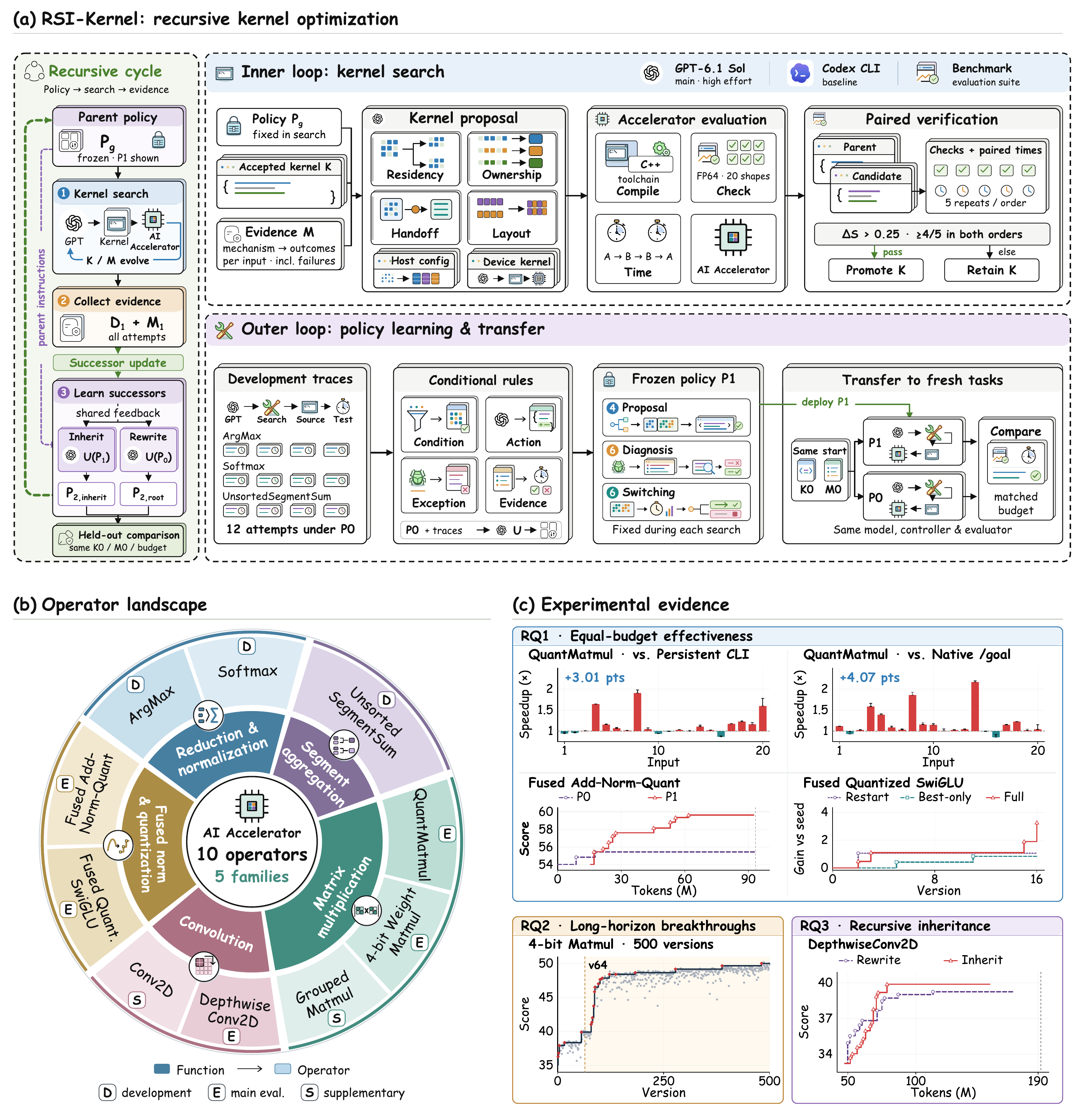}
\caption{\textbf{Overview of RSI-Kernel, operator landscape, and headline results.} \textbf{(a)} Dual-loop recursive kernel optimization coupling evidence-guided inner-loop search with outer-loop rule distillation and parent-inherited policy updates (\secref{sec:rsi-kernel}). \textbf{(b)} Benchmark landscape of 10 accelerator operators across five families partitioned into development (D), main evaluation (E), and supplementary (S) suites. \textbf{(c)} Headline experimental evidence across RQ1 (equal-budget effectiveness and ablations), RQ2 (long-horizon breakthroughs), and RQ3 (recursive policy inheritance) (\secref{sec:experiment}).}
\label{fig:overview}
\end{figure*}

\subsection{RSI-Kernel}
\label{sec:rsi-kernel}
\label{sec:state}
\label{sec:rule-learning}
\label{sec:recursive}
\figref{fig:overview} summarizes RSI-Kernel's two coupled loops: an inner loop (our evidence-guided controller) that refines kernels within a task under a frozen policy, and an outer loop that distills completed traces into conditional rules carried across tasks and generations.

\paragraph{Decoupled persistent state $(K, M, P_g)$.}
Formally, RSI-Kernel replaces unstructured session transcripts with three explicit state objects:
\begin{list}{\raisebox{0.1ex}{$\scriptstyle\bullet$}}{%
  \setlength{\leftmargin}{1.15em}%
  \setlength{\labelwidth}{0.7em}%
  \setlength{\labelsep}{0.45em}%
  \setlength{\itemsep}{2pt}%
  \setlength{\parsep}{0pt}%
  \setlength{\topsep}{3pt}%
}
\item \textbf{Accepted kernel ($K$).} The current verified incumbent, updated only when a candidate passes all FP64 checks and paired hardware promotion gates.
\item \textbf{Mechanism evidence ($M$).} A structured map linking each attempted source edit and targeted mechanism to its per-input hardware outcomes---updated by both accepted and rejected candidates so failed trials remain reusable diagnostics.
\item \textbf{Frozen search policy ($P_g$).} Compact conditional decision rules from generation $g$ ($P_0, P_1, P_2$), held fixed throughout deployment on unseen operators.
\end{list}

\paragraph{Inner loop: evidence-guided kernel search.}
At each step, the inner-loop controller prompts the backbone with $(K, M, P_g)$ and the operator contract to propose a sequentially indexed candidate (v1, v2, \dots). The candidate is compiled on-device, verified in FP64 across all 20 benchmark shapes, and benchmarked head-to-head against incumbent $K$ under a paired ABBA schedule ($A \rightarrow B \rightarrow B \rightarrow A$, alternating baseline~$A$ and candidate~$B$ across both execution orders to cancel thermal drift and caching bias) on a dedicated AI accelerator (\secref{sec:setup}). Only candidates clearing correctness and the paired performance threshold replace $K$; all others leave $K$ unchanged, yet every attempt logs its edited mechanism and per-input speedups or regressions into $M$. On multi-candidate plateaus---where local tweaks preserve the same dominant hardware cost---the controller retrieves relevant evidence from $M$ and replans around data residency, task ownership, compute layout, or pipeline handoff rather than making unguided edits.

\begin{table}[!t]
\centering
\caption{\textbf{Representative rules in learned policy $P_1$.} Each conditional rule maps an observable condition to a concrete search decision. \appref{app:policy} lists all 16 rules.}
\label{tab:rule-examples}
{\datatable\begin{tabularx}{\columnwidth}{L{.21\columnwidth}|>{\raggedright\arraybackslash}X}\toprule
\rowcolor{tblhead}\textbf{Category} & \textbf{Condition $\rightarrow$ Action}\\\midrule
Proposal & Contiguous rows share vector work $\rightarrow$ group rows and mask partial packets before output.\\
\rowcolor{tblstripe}Diagnosis & A claimed fast path changes $\rightarrow$ verify host dispatch, device dispatch, and launch geometry agree.\\
Switching & A new layout needs preprocessing $\rightarrow$ price both scans and the extra launch before adopting it.\\
\rowcolor{tblstripe}Switching & A bounded tile or transfer repair exists $\rightarrow$ weigh its cost against a full kernel rewrite.\\\bottomrule
\end{tabularx}}
\end{table}

\paragraph{Outer loop: rule distillation and recursive inheritance.}
Across completed development traces, the outer updater distills execution history and extracted mechanism evidence into compact conditional rules pairing an observable workload or failure condition with a concrete action and exception. For example, a compiler-rejected packed-key conversion on ArgMax yields a rule checking value bounds before narrowing bit width while keeping a full-width fallback; extra metadata scans on UnsortedSegmentSum yield a switching rule pricing preprocessing launches before adopting a grouped layout. Updating from unlearned $P_0$ across three development operators produces our first-generation policy $P_1$ with 16 rules---4 proposal, 6 diagnostic, and 6 switching rules covering contiguous vector grouping, partial-tile masking, host--device dispatch consistency, and preprocessing cost (\tabref{tab:rule-examples}; full catalog in \appref{app:policy})---which is frozen before deployment on unseen operators.

For fair comparisons against external agents and unlearned baselines, every evaluation enforces equal-budget accounting under total token budget $B$: full policy-acquisition tokens (development searches plus rule synthesis) are charged upfront alongside all planning, generation, reflection, and failed-attempt tokens during search, scoring each system strictly on the latest accepted kernel $K$ produced within $B$.

Because a learned policy both guides new experience collection and serves as an editable artifact, RSI-Kernel updates policies recursively ($P_0 \rightarrow P_1 \rightarrow P_2$). To isolate the value of carrying learned rules across generations, we hold a fixed feedback package collected under $P_1$ and invoke the outer updater twice under identical model, prompt schema, and update budget: \emph{parent inheritance} ($P_{2,\mathrm{inherit}}$, initialized from $P_1$) versus \emph{root rewriting} ($P_{2,\mathrm{root}}$, initialized from unlearned $P_0$). Both frozen successors are deployed on held-out operators under identical budget $B$; their paired benchmark score difference $\Delta_{\mathrm{inherit}}$ (score of $P_{2,\mathrm{inherit}}$ minus $P_{2,\mathrm{root}}$) directly isolates cross-generation rule inheritance under fixed experience and updater compute. Both successors obey identical serialization bounds (24\,KB rule text, 26\,KB serialized; \appref{app:successor}) and stay frozen during held-out search, ensuring any gain reflects retained priors rather than larger prompt capacity.

\begin{table*}[!t]
\centering
  \includegraphics[width=\textwidth]{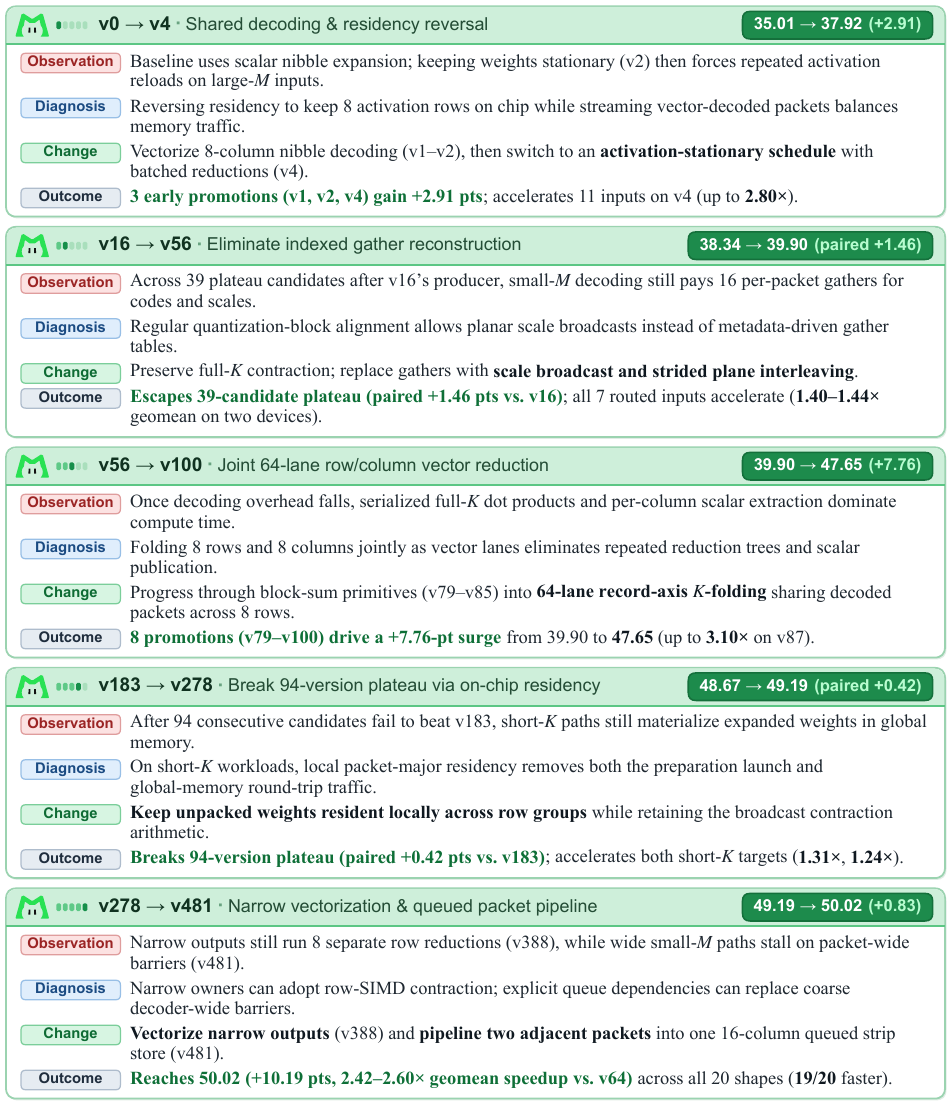}%
\caption{\textbf{Long-horizon structural evolution on 4-bit Weight Matmul (v0 $\rightarrow$ v481).} Five decisive milestones from the 500-version search under frozen $P_1$ (cf.\ \figref{fig:horizon}). Each card pairs an observed bottleneck, diagnosis, structural redesign, and outcome; header badges report trajectory endpoints, with paired ABBA retest deltas (\emph{paired}) labeled on single-step plateau transitions, culminating in +10.19 points (2.42--2.60$\times$ geomean) over v64.}
\label{tab:q4-evolution}
\end{table*}

\subsection{RSI-Kernel in Action: 4-Bit Weight Matmul}
\label{sec:q4-decisions}

To illustrate RSI-Kernel in practice, we walk through a 500-version 4-bit weight matmul search---using standard matmul dimensions $(M\times K)\times(K\times N)$ for rows, reduction, and output columns---showing how decoupled evidence and frozen rules drive structural breakthroughs.

\paragraph{Evolution trajectory.}
\figref{fig:horizon} plots the 500-version 4-bit weight matmul search under frozen $P_1$, where 20 structural edits pass paired verification---15 beyond v64. \tabref{tab:q4-evolution} traces five decisive milestones across this trajectory, each linking an observed bottleneck to its diagnosis, structural change, and verified outcome. Early promotions (\texttt{v0}\,$\rightarrow$\,\texttt{v4}) replace scalar nibble expansion with shared vector decoding and reverse operand residency to keep eight activation rows on chip after profiling exposes large-$M$ regressions. After 39 intervening candidates stall on v16's shared producer, \texttt{v56} eliminates indexed gathers via scale broadcast and strided plane interleaving, accelerating all 7 routed inputs by 1.40--1.44$\times$.

\paragraph{Sustaining breakthroughs past deep plateaus.}
Once decoding overhead falls, the dominant cost shifts to contraction and data movement. Eight promotions across \texttt{v56}\,$\rightarrow$\,\texttt{v100} lift the score from 39.90 to 47.65 by reorganizing serialized dot products into 64-lane record-axis block reductions. Even after 94 consecutive candidates fail to beat v183, mechanism evidence $M$ isolates global-memory weight staging on short reduction-dimension (short-$K$) shapes: \texttt{v278} keeps unpacked weights resident locally across row groups (1.31$\times$ and 1.24$\times$ on targeted short-$K$ shapes). Finally, \texttt{v388} and \texttt{v481} vectorize narrow outputs (1.37$\times$) and replace decoder-wide barriers with queued two-packet strip pipelining, reaching 50.02 (+10.19 points, 2.42--2.60$\times$ speedup over v64). Throughout, RSI-Kernel preserves proven compute paths and replaces whichever hardware mechanism bottlenecks next. \secref{sec:experiment} systematically quantifies these equal-budget, long-horizon, and cross-generation gains across AI accelerator operators.

\section{Experiments}
\label{sec:experiment}
We evaluate RSI-Kernel on a dedicated AI accelerator across three research questions spanning progressively deeper uses of search compute:
\begin{list}{{\color{figureaccent}\raisebox{0.15ex}{$\scriptstyle\bullet$}}}{%
  \setlength{\topsep}{2.5pt}\setlength{\partopsep}{0pt}\setlength{\itemsep}{2pt}%
  \setlength{\parsep}{0pt}\setlength{\leftmargin}{1.1em}\setlength{\labelsep}{0.45em}\setlength{\labelwidth}{0.5em}}
\item \textbf{RQ1 (Equal-Budget Effectiveness).} \emph{Does RSI-Kernel outperform coding-agent baselines under matched token budgets, even after charging upfront policy learning?}
\item \textbf{RQ2 (Extended-Budget Breakthroughs).} \emph{Does scaling search budgets break long plateaus to uncover new structural optimizations, and how do explicit rules accelerate escape?}
\item \textbf{RQ3 (Recursive Policy Inheritance).} \emph{When updating a policy from new experience, does inheriting a learned parent improve kernel quality and token efficiency over rewriting from scratch?}
\end{list}
\tabref{tab:task-settings} summarizes the evaluation tasks, comparisons, and budgets; \secref{sec:kda-case} then applies inner-loop kernel refinement to Kimi Delta Attention (KDA) under real-world serving workloads.

\subsection{Experimental Setup}
\label{sec:setup}
\paragraph{Tasks and hardware.}
All benchmark experiments optimize native C++ kernels on a single AI accelerator family using a standardized kernel benchmark suite. Each operator fixes its computation, data type, and suite of 20 input shapes. Paired comparisons always start from the same verified seed kernel $K_0$, input contract, and initial task memory $M_0$, and every promoted kernel passes independent FP64 numerical verification across all 20 shapes.

\begin{table*}[!t]\centering
\caption{\textbf{Overview of evaluation tasks, comparisons, and budgets.} All benchmark tasks run on a dedicated AI accelerator (20 input shapes per operator) using GPT-6.1 Sol (high reasoning effort). Token budgets include full upfront policy acquisition.}
\label{tab:task-settings}
{\datatable\begin{tabularx}{\textwidth}{L{.046\textwidth}|L{.265\textwidth}|>{\raggedright\arraybackslash}X|L{.274\textwidth}}\toprule
\rowcolor{tblhead}\textbf{RQ} & \textbf{Operator} & \textbf{Comparison} & \textbf{Budget / Horizon}\\\midrule
RQ1 & QuantMatmul & RSI-Kernel vs.\ Persistent CLI \& \texttt{/goal} & Matched baseline ceilings\\
\rowcolor{tblstripe}RQ1 & Fused Add--Norm--Quant & Policy ablation ($P_0$ vs.\ $P_1$) & Matched ceiling (64 versions)\\
RQ1 & QuantMatmul & Policy ablation ($P_0$ vs.\ $P_1$) & Short \& long ceilings; repeats\\
\rowcolor{tblstripe}RQ1 & Fused Quantized SwiGLU & Controller: Restart / Best-only / Full & Fixed 16 versions\\\midrule
RQ2 & 4-bit Weight Matmul & Extended search under frozen $P_1$ & 64 $\rightarrow$ 500 versions\\
\rowcolor{tblstripe}RQ2 & DepthwiseConv2D & Extended search \& repeat run & 64 + 16 versions (2 runs)\\
RQ2 & QuantMatmul & Plateau fork: facts vs.\ explicit rules & Matched checkpoints ($\le$7.5M)\\\midrule
\rowcolor{tblstripe}RQ3 & DepthwiseConv2D & Successor: $P_0\!\rightarrow\!P_2$ vs.\ $P_1\!\rightarrow\!P_2$ & 192M cap (64 versions)\\\bottomrule
\end{tabularx}}
\end{table*}

\paragraph{Models, baselines, and controllers.}
All main experiments use GPT-6.1 Sol (high reasoning effort) with the same seed kernel $K_0$ and hardware evaluator. We compare full RSI-Kernel (full inner-loop controller with learned policy $P_1$) against two coding-agent baselines: \textbf{Persistent CLI} (a continuous Codex CLI session) and \textbf{Native \texttt{/goal}} (an autonomous goal-driven optimization loop). Internal ablations hold the backbone fixed and vary either the search policy ($P_0$ vs.\ $P_1$ under the full controller) or the controller state under fixed $P_0$: \textbf{Restart} (proposes each candidate fresh from $K_0$), \textbf{Best-only} (retains only the incumbent kernel $K$), and \textbf{Full controller} (retains $K$, mechanism evidence $M$, and stagnation replanning).

\paragraph{Policy learning and budget accounting.}
We learn $P_1$ from four $P_0$ attempts on each of three development operators---ArgMax, Softmax, and UnsortedSegmentSum---plus one outer-updater call (15.5M exact, rounded to 16M tokens). For RQ3 successor construction, we collect 16 QuantMatmul attempts under $P_1$ (32M tokens) and invoke the outer updater under a 4M-token cap, totaling 48M acquisition tokens per $P_2$ successor. DepthwiseConv2D and fused quantized SwiGLU remain strictly held out from all development and feedback traces.

Every token-budgeted comparison charges full upfront policy acquisition (0 for external baselines and $P_0$; 16M for $P_1$; 48M for $P_2$) alongside all input, cached-input, and output tokens across planning, generation, reflection, and failed attempts. Under a budget ceiling $B$, each system is evaluated on its latest accepted kernel $K$ produced within $B$. Main-text token budgets are rounded to the nearest million for readability; exact counts appear in \appref{app:costs} and \appref{app:successor}.

\paragraph{Metrics and verification.}
Final kernels are rebuilt and timed head-to-head on a dedicated AI accelerator under a paired ABBA schedule (baseline~$A$, candidate~$B$, candidate~$B$, baseline~$A$; five post-warmup repeats per shape in each order to cancel thermal and order drift). We evaluate each kernel using the benchmark's composite score: for candidates that compile and pass all FP64 checks, the correctness contribution is fixed and each of the 20 input shapes contributes equally to the normalized performance term (\appref{app:paired-measurements}). A candidate is promoted only if it gains over 0.25 points and wins at least 4 of 5 repeats in both ABBA orders. We report the mean paired score gain $\Delta S$ across both orders together with per-input latency speedups (baseline divided by candidate latency) and their geometric mean.

\subsection{RQ1: Equal-Budget Effectiveness}
\label{sec:transfer}
We first test whether RSI-Kernel delivers faster kernels than strong coding-agent baselines under matched token budgets even when paying the full 16M-token policy acquisition upfront, and then ablate both the learned policy and the inner-loop controller (\tabref{tab:rq1-method}).

\subsubsection{Comparison with External Coding Agents}
\begin{table*}[!t]\centering
\caption{\textbf{RQ1 main results: side-by-side equal-budget comparisons and controlled ablations.} Each row pairs a baseline (left) against our method (middle) and reports the head-to-head hardware gain (right). Token counts (in millions) for $P_1$ already include the full 16M-token upfront policy learning cost; $\Delta S$ is the mean paired benchmark gain across both ABBA orders, and Wins lists positive repeats per order (Order~I, Order~II). All rows clear the promotion gate.}
\label{tab:rq1-method}
{\datatable\begin{tabularx}{\textwidth}{L{.264\textwidth}|L{.142\textwidth}c||L{.156\textwidth}c||Yc}\toprule
\rowcolor{tblhead}\textbf{Task} & \multicolumn{2}{c||}{\textbf{Baseline (Control)}} & \multicolumn{2}{c||}{\textbf{Ours}} & \multicolumn{2}{c}{\textbf{Head-to-Head}}\\
\rowcolor{tblhead} & Method & Tok / Cand & Method & Tok / Cand & $\Delta S \uparrow$ & Wins\\\midrule
\tblgroup{7}{External Coding-Agent Baselines (QuantMatmul; each row capped at baseline's own spend)}
QuantMatmul & Persistent CLI & 92M / 15 & \textbf{RSI-Kernel ($P_1$)} & \textbf{90M / 35} & \cellcolor{tblours}\textbf{+3.01} & \cellcolor{tblours}\textbf{5/5, 5/5}\\
\rowcolor{tblstripe}QuantMatmul & Native \texttt{/goal} & 95M / 13 & \textbf{RSI-Kernel ($P_1$)} & \textbf{93M / 36} & \cellcolor{tblours}\textbf{+4.07} & \cellcolor{tblours}\textbf{5/5, 5/5}\\\midrule
\tblgroup{7}{Policy Ablation (Fixed full controller; each row capped at $P_0$'s own spend)}
Fused Add--Norm--Quant & Controller + $P_0$ & 93M / 64 & \textbf{Controller + $P_1$} & \textbf{92M / 57} & \cellcolor{tblours}\textbf{+4.27} & \cellcolor{tblours}\textbf{5/5, 5/5}\\
\rowcolor{tblstripe}QuantMatmul (short) & Controller + $P_0$ & 26M / 16 & \textbf{Controller + $P_1$} & \textbf{25M / 6} & \cellcolor{tblours}\textbf{+3.08} & \cellcolor{tblours}\textbf{5/5, 5/5}\\
QuantMatmul (long) & Controller + $P_0$ & 66M / 32 & \textbf{Controller + $P_1$} & \textbf{66M / 24} & \cellcolor{tblours}\textbf{+0.54} & \cellcolor{tblours}\textbf{5/5, 4/5}\\\midrule
\tblgroup{7}{Controller Ablation (Fixed unlearned $P_0$; 16 candidates per arm)}
Fused Quantized SwiGLU & Restart & 16 cand. & \textbf{Full controller} & \textbf{16 cand.} & \cellcolor{tblours}\textbf{+2.26} & \cellcolor{tblours}\textbf{5/5, 5/5}\\
\rowcolor{tblstripe}Fused Quantized SwiGLU & Best-only & 16 cand. & \textbf{Full controller} & \textbf{16 cand.} & \cellcolor{tblours}\textbf{+2.45} & \cellcolor{tblours}\textbf{5/5, 5/5}\\\bottomrule
\end{tabularx}}
\end{table*}

\begin{figure*}[!t]
\centering
\includegraphics[width=\textwidth]{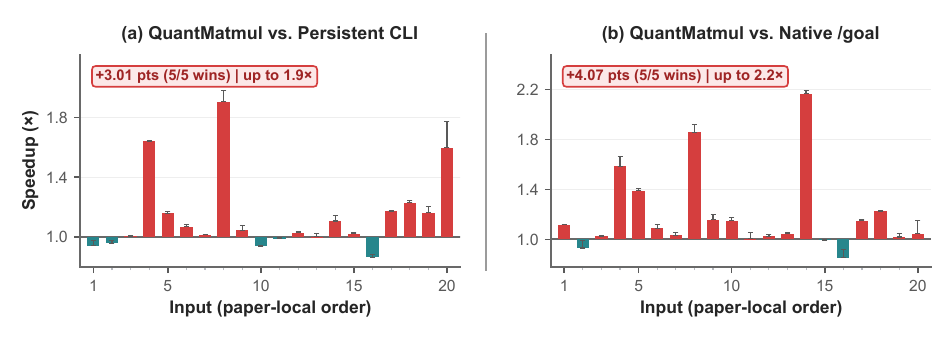}
\caption{\textbf{Per-input QuantMatmul speedups against external coding agents under matched token ceilings.} Twenty-shape latency speedups of RSI-Kernel over (a)~Persistent CLI and (b)~Native \texttt{/goal} under matched upfront-charged budgets (exact totals and gains in \tabref{tab:rq1-method}). Bars start at $1\times$ (rose indicates speedup; teal indicates slowdown) and whiskers span both ABBA timing orders.}
\label{fig:quant}
\end{figure*}

On QuantMatmul, Persistent CLI and Native \texttt{/goal} consume 92M tokens (15 candidates) and 95M tokens (13 candidates), respectively. Evaluated strictly within each baseline's own spend, RSI-Kernel uses 90M and 93M total tokens---already including the full 16M-token upfront policy learning---yet outperforms \textbf{Persistent CLI by +3.01 points} and \textbf{Native \texttt{/goal} by +4.07 points} in head-to-head hardware timing, winning 5/5 paired trials in both orders (\tabref{tab:rq1-method}; \figref{fig:quant}).

Two causal drivers explain this equal-budget margin:
\begin{list}{{\color{figureaccent}\raisebox{0.15ex}{$\scriptstyle\bullet$}}}{%
  \setlength{\topsep}{2.5pt}\setlength{\partopsep}{0pt}\setlength{\itemsep}{2pt}%
  \setlength{\parsep}{0pt}\setlength{\leftmargin}{1.1em}\setlength{\labelsep}{0.45em}\setlength{\labelwidth}{0.5em}}
\item \textbf{Higher candidate throughput via structured state.} Keeping $(K, M, P_1)$ concise instead of replaying a growing transcript lets RSI-Kernel verify over 2$\times$ as many hardware candidates inside the same budget (35 vs.\ 15 within 90M tokens; 36 vs.\ 13 within 93M tokens).
\item \textbf{High-impact structural targeting via learned rules.} Frozen policy $P_1$ steers search toward core hardware bottlenecks---including tile-level producer--consumer notification (v29) and contiguous 256-column right-operand packing (v36)---lifting the most demanding shapes by up to 2.1$\times$ (\figref{fig:quant}).
\end{list}
Because $P_1$ is reused without retraining, amortizing acquisition across two independent QuantMatmul searches (8M tokens per run) lets RSI-Kernel surpass both baselines after just 12M--15M tokens and less verification wall time than either control (\appref{app:costs}).

\subsubsection{Policy Ablation: Value of Learned Rules}
\begin{figure*}[!t]
\centering
\includegraphics[width=\textwidth]{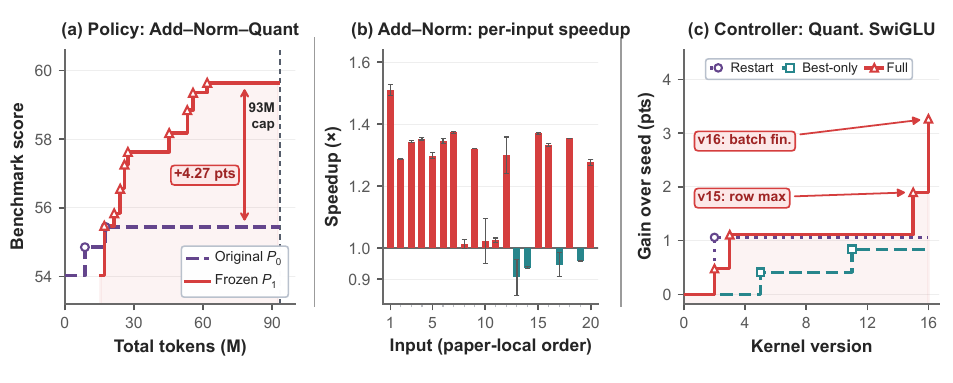}
\caption{\textbf{Controlled ablations isolate gains from learned rules and structured controller state.} (a)~Equal-budget search trajectories of unlearned $P_0$ vs.\ upfront-charged $P_1$ on fused add--norm--quant (93M ceiling). (b)~Corresponding 20-shape per-input latency speedups of $P_1$ over $P_0$. (c)~Controller-state ablation on fused quantized SwiGLU under fixed $P_0$ (16 candidates), comparing Restart, Best-only, and Full controller.}
\label{fig:rq1-final}
\label{fig:mechanisms}
\end{figure*}

To separate the contribution of learned rules from the inner-loop controller itself, we hold the seed kernel, full controller, and token ceiling fixed while swapping unlearned $P_0$ for frozen $P_1$ (\tabref{tab:rq1-method}).

\paragraph{Fused Add--Norm--Quant.}
Running $P_0$ for 64 candidates sets a 93M-token ceiling. Even after paying the 16M-token acquisition charge upfront (funding 57 candidates within 92M tokens), $P_1$ leads by \textbf{+4.27 points} with 5/5 wins in both orders. \figrefsub{fig:rq1-final}{a} exposes the structural difference: $P_0$ lands only two early promotions before stalling after v13 for its remaining 51 candidates, whereas $P_1$ surpasses $P_0$'s entire 64-candidate peak on its first candidate and sustains nine promotions through v33, yielding broad 1.3--1.5$\times$ speedups across shapes (\figrefsub{fig:rq1-final}{b}).

\paragraph{QuantMatmul.}
Learned rules deliver consistent net gains across both short and longer budget regimes on QuantMatmul. Charging the full 16M-token acquisition upfront, $P_1$ beats $P_0$ by \textbf{+3.08 points} under a tight 26M-token ceiling (6 candidates, introducing explicit row ownership and metadata reuse) and preserves a \textbf{+0.54-point} lead at 66M tokens (24 candidates, adding padded output slots for group handoff). Across two independent 16-candidate runs, crossing both $P_1$ kernels against both $P_0$ kernels retains all four advantages (+3.17 to +3.85 points) and accelerates the same 14 of 20 shapes by at least 5\% (\appref{app:repeated-searches}).

\subsubsection{Controller Ablation: Structured Search State}
\label{sec:ablation}
Finally, we isolate the inner-loop controller by fixing unlearned policy $P_0$ and comparing \textbf{Restart}, \textbf{Best-only}, and \textbf{Full controller} over 16 candidates on held-out fused dequantization, SwiGLU, and requantization (fused quantized SwiGLU; \tabref{tab:design}). Full controller outperforms Restart by \textbf{+2.26 points} and Best-only by \textbf{+2.45 points} (\tabref{tab:rq1-method}), showing that retaining the incumbent kernel $K$ alone is insufficient to break search plateaus.

\begin{table}[!t]\centering
\caption{\textbf{Ablation matrix across controller and policy components.} Controller ablations compare the top three rows under $P_0$; policy ablations compare the bottom two rows under Full controller.}
\label{tab:design}
{\datatable\begin{tabularx}{\linewidth}{L{.29\linewidth}|ccY|c}\toprule
\rowcolor{tblhead}\textbf{Configuration} & \textbf{Best} & \thcell{\textbf{Evidence}\\\textbf{+ replan}} & \thcell{\textbf{Learned}\\\textbf{rules}} & \textbf{Policy}\\\midrule
Restart & --- & --- & --- & $P_0$\\
\rowcolor{tblstripe}Best-only & $\checkmark$ & --- & --- & $P_0$\\
Full controller & $\checkmark$ & $\checkmark$ & --- & $P_0$\\
\rowcolor{tblours}\textbf{RSI-Kernel} & $\checkmark$ & $\checkmark$ & $\checkmark$ & $P_1$\\\bottomrule
\end{tabularx}}
\end{table}

\figrefsub{fig:mechanisms}{c} shows how structured evidence $M$ changes late search behavior. Whereas Restart and Best-only flatten early, Full controller uses prior per-input profiles to target two late row-level breakthroughs:
\begin{list}{{\color{figureaccent}\raisebox{0.15ex}{$\scriptstyle\bullet$}}}{%
  \setlength{\topsep}{2.5pt}\setlength{\partopsep}{0pt}\setlength{\itemsep}{2pt}%
  \setlength{\parsep}{0pt}\setlength{\leftmargin}{1.1em}\setlength{\labelsep}{0.45em}\setlength{\labelwidth}{0.5em}}
\item \textbf{Row-maxima reduction (v15).} Reducing short blocks directly to row maxima accelerates the targeted shape by 1.30$\times$.
\item \textbf{Batched row finalization (v16).} Batching row finalization with scale computation accelerates its target shape by 2.27$\times$, reproducing at 2.35$\times$ on a second accelerator.
\end{list}

Notably, Best-only slightly trails even Restart (Full controller leads Best-only by +2.51/+2.39 points across ABBA orders vs.\ +2.39/+2.12 over Restart; \appref{app:dequant-controller}). Retaining only incumbent code $K$ without per-input timing diagnostics or failure history $M$ anchors edits near early local optima, whereas structured evidence redirects search toward residual high-latency shapes across the 20-input profile---driving late gains even under unlearned $P_0$ (\appref{app:backbone}).

\findingbox{RQ1 Key Finding}{\begin{findinglist}
\item \textbf{External baselines:} Even after charging the full 16M-token policy learning upfront, RSI-Kernel beats Persistent CLI (\textbf{+3.01 pts}) and Native \texttt{/goal} (\textbf{+4.07 pts}) on QuantMatmul within each baseline's own budget.
\item \textbf{Causal ablations:} Both learned rules ($P_1$ over $P_0$, up to \textbf{+4.27 pts} on fused add--norm--quant) and evidence-guided replanning (\textbf{+2.26 to +2.45 pts} on fused quantized SwiGLU) drive independent gains.
\end{findinglist}}

\FloatBarrier
\subsection{RQ2: Breakthroughs Under Additional Budget}
\label{sec:additional-budget}
\label{sec:mechanisms}
Even strong kernel optimizers hit multi-candidate plateaus before discovering an architectural shift. Freezing the policy within each trajectory, we ask two questions: whether extended search converts retained code and mechanism evidence into structural breakthroughs (\tabref{tab:rq2-evidence}), and how explicit conditional rules accelerate plateau escape.

\begin{table*}[!t]\centering
\caption{\textbf{Structural breakthroughs unlocked by extended search.} Top rows compare each post-plateau child against its immediate parent; the bottom row reports cumulative 500-version scaling over v64.}
\label{tab:rq2-evidence}
{\datatable\begin{tabularx}{\textwidth}{L{.218\textwidth}|>{\raggedright\arraybackslash}X|L{.208\textwidth}|L{.224\textwidth}}\toprule
\rowcolor{tblhead}\textbf{Transition} & \textbf{Structural Redesign} & \textbf{Affected Shapes} & \textbf{Measured Gain}\\\midrule
4-bit Matmul: v16 $\rightarrow$ v56 & Scale broadcast \& plane interleave & 7/7 routed (2 devices) & 1.40--1.44$\times$ geomean\\
\rowcolor{tblstripe}4-bit Matmul: v183 $\rightarrow$ v278 & Local row-group weight residency & 2 short-$K$ shapes & +0.42 pts (1.31$\times$, 1.24$\times$)\\
Depthwise: v14 $\rightarrow$ v39 & Shifted-window grouping (FP16) & 6/6 routed FP16 & All 6 shapes faster\\
\rowcolor{tblstripe}Depthwise: v3 $\rightarrow$ v13 & Row-aligned local output + DMA & 14/14 routed (2 devices) & +1.92 pts (1.52--1.55$\times$)\\\midrule
4-bit Matmul: v64 $\rightarrow$ v500 & Row-vectorized reduce + pipeline & 19/20 shapes & +10.19 pts (2.42--2.60$\times$)\\\bottomrule
\end{tabularx}}
\end{table*}

\subsubsection{Extended Search Uncovers Structural Redesigns}
\label{sec:q4-horizon}
\begin{figure*}[!t]
\centering\includegraphics[width=\textwidth]{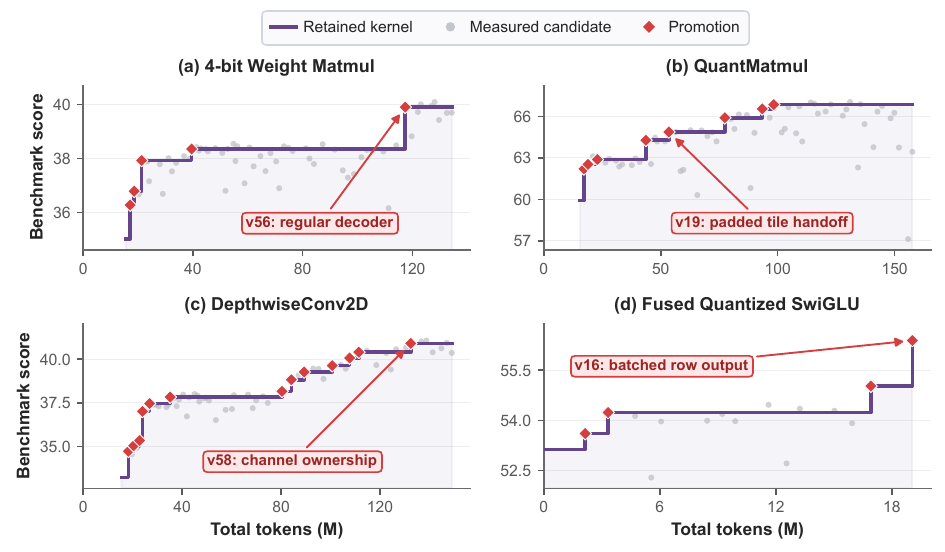}
\caption{\textbf{Complete search trajectories link extended compute to structural kernel redesigns.} Panels (a--c) run 64 candidates under frozen learned $P_1$, whereas panel (d) shows the 16-candidate unlearned-$P_0$ run from the RQ1 controller ablation, confirming that evidence-guided breakthroughs arise across operator families both with and without learned rules. Step curves track the retained incumbent, dots mark evaluated candidates, and diamonds mark accepted promotions; horizontal axes include policy acquisition for $P_1$.}
\label{fig:full-searches}
\end{figure*}

\figref{fig:full-searches} plots complete inner-loop search trajectories across all four main benchmark operators, showing that evidence-guided plateau escape occurs both with frozen learned rules ($P_1$) and even without them under unlearned $P_0$. Across operators, non-promoting trials accumulate diagnostic evidence in $M$ so later proposals preserve proven compute cores while replacing the next hardware bottleneck.

\begin{figure}[!t]\centering
\includegraphics[width=\columnwidth]{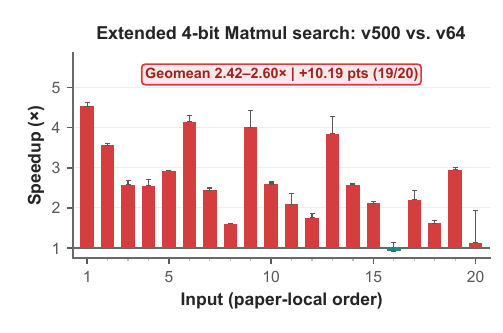}
\caption{\textbf{Per-input 4-bit weight matmul speedups from extended 500-version search (v500 vs.\ v64).} Shape-by-shape latency speedups across all 20 benchmark inputs from the 15 late promotions beyond v64. Bars start at $1\times$ and whiskers span both ABBA timing orders.}
\label{fig:q4-late-inputs}
\end{figure}

\paragraph{4-bit weight matmul extended-search speedup distribution.}
Complementing the 500-version mechanism walkthrough in \secref{sec:q4-decisions} (\tabref{tab:q4-evolution}), \figref{fig:q4-late-inputs} breaks down the cumulative per-input speedup of the 15 late promotions beyond v64. Head-to-head evaluation of v500 against v64 confirms a \textbf{+10.19-point gain} (5/5 wins in both ABBA orders) and a \textbf{2.42--2.60$\times$ geometric-mean speedup}, accelerating \textbf{19 of 20 benchmark shapes} by up to \textbf{4.6$\times$}.

\paragraph{Cross-operator generalization on DepthwiseConv2D.}
Extended search discovers analogous data-movement redesigns on spatial convolution (\tabref{tab:rq2-evidence}):
\begin{list}{{\color{figureaccent}\raisebox{0.15ex}{$\scriptstyle\bullet$}}}{%
  \setlength{\topsep}{2.5pt}\setlength{\partopsep}{0pt}\setlength{\itemsep}{2pt}%
  \setlength{\parsep}{0pt}\setlength{\leftmargin}{1.1em}\setlength{\labelsep}{0.45em}\setlength{\labelwidth}{0.5em}}
\item \textbf{64-candidate trajectory.} An early whole-plane transfer accelerates 12 inputs by 1.77$\times$. After a 24-candidate plateau, v39 groups shifted windows for short FP16 planes (accelerating all 6 routed shapes), and v58 assigns complete channels across batches for a \textbf{2.43$\times$} speedup on its target FP32 shape.
\item \textbf{Independent 16-candidate repeat.} After a 9-candidate plateau at v3, v13 replaces short-row output gathers with row-aligned local storage and multirow DMA, accelerating all \textbf{14 routed inputs by 1.52--1.55$\times$} across two accelerators (\textbf{+1.92 points}; \tabref{tab:rq2-evidence}).
\end{list}

\subsubsection{Directing Search at a Shared Plateau}
\label{sec:fork}
To isolate why explicit rules accelerate plateau escape, we take a stalled QuantMatmul run (six consecutive candidates stuck at incumbent v10) and fork it from that exact checkpoint into two controlled continuation branches sharing the same starting kernel (v10), the same eight factual profiling observations from $M$, and the same 70K-token diagnosis budget:
\begin{list}{{\color{figureaccent}\raisebox{0.15ex}{$\scriptstyle\bullet$}}}{%
  \setlength{\topsep}{2.5pt}\setlength{\partopsep}{0pt}\setlength{\itemsep}{2pt}%
  \setlength{\parsep}{0pt}\setlength{\leftmargin}{1.1em}\setlength{\labelsep}{0.45em}\setlength{\labelwidth}{0.5em}}
\item \textbf{Facts-only branch (control):} continues searching using only the eight factual bottleneck observations, without conditional search rules.
\item \textbf{Rule-guided branch (treatment):} receives the exact same eight factual observations \emph{plus} explicit conditional rules directing it to vary producer--consumer notification granularity and metadata lifetime while preserving the contraction arithmetic.
\end{list}

\begin{table}[!t]\centering
\caption{\textbf{Shared-plateau intervention on QuantMatmul.} Both branches fork from stalled incumbent v10 with the same 70K-token diagnosis. Shading distinguishes the facts-only control (lavender) from rule-guided promotions (rose); $\Delta S$ reports mean paired benchmark gain over facts-only continuation at matched token checkpoints (5/5 wins in both ABBA orders).}
\label{tab:rq2-plateau}
{\datatable\begin{tabularx}{\columnwidth}{>{\raggedright\arraybackslash}X|c|c|c}\toprule
\rowcolor{tblhead}\textbf{Branch / Promotion} & \textbf{Tokens} & \textbf{$\Delta S \uparrow$} & \textbf{Wins}\\\midrule
\rowcolor{tblctrl}Facts-only: v6 escape & 7.5M & --- & ---\\\midrule
\rowcolor{tblours}Rules v1: Per-tile notify & \textbf{1.2M (6$\times$)} & +0.78 & 5/5\\
\rowcolor{tblours!48!white}Rules v2: Resident scale & 2.3M & +1.72 & 5/5\\
\rowcolor{tblours}Rules v5: Resident bias & 5.6M & +1.57 & 5/5\\\bottomrule
\end{tabularx}}
\end{table}

Comparing the two branches at matched token checkpoints, explicit rules cut discovery cost by \textbf{6$\times$} (\tabref{tab:rq2-plateau}; full trace in \appref{app:fork}), converting the shared diagnosis into three rapid promotions over the facts-only control:
\begin{list}{{\color{figureaccent}\raisebox{0.15ex}{$\scriptstyle\bullet$}}}{%
  \setlength{\topsep}{2.5pt}\setlength{\partopsep}{0pt}\setlength{\itemsep}{2pt}%
  \setlength{\parsep}{0pt}\setlength{\leftmargin}{1.1em}\setlength{\labelsep}{0.45em}\setlength{\labelwidth}{0.5em}}
\item \textbf{v1 (1.2M tokens, 4.2 min; +0.78 pts):} notifying the epilogue stage as each output tile completes, accelerating all 5 affected shapes ($\ge$1.09$\times$ geomean).
\item \textbf{v2 (2.3M tokens; +1.72 pts):} channel-scale panel kept resident across row subtiles.
\item \textbf{v5 (5.6M tokens; +1.57 pts):} converted integer bias panel kept resident across row subtiles.
\end{list}
By contrast, facts-only continuation requires 6 candidates, 7.5M tokens, and 25 minutes to discover a related two-tile schedule. Factual profiling localizes \emph{where} time sits on v10 yet leaves edits unconstrained, whereas conditional rules bind stalls directly to notification granularity and metadata residency without disturbing contraction compute (\appref{app:fork})---shifting structural fixes into early budgets and directly motivating policy inheritance in RQ3.

\findingbox{RQ2 Key Finding}{\begin{findinglist}
\item \textbf{Breaking deep plateaus:} Scaling search under frozen policies uncovers late structural breakthroughs (\textbf{+10.19 pts} and \textbf{2.42--2.60$\times$} over v64 on 4-bit weight matmul; \textbf{1.52--1.55$\times$} across 14 DepthwiseConv2D shapes).
\item \textbf{Rule-accelerated escape:} Conditional rules cut escape cost by \textbf{6$\times$} over factual history (\textbf{1.2M vs.\ 7.5M} tokens).
\end{findinglist}}

\subsection{RQ3: Recursive Policy Inheritance}
\label{sec:inheritance}
\label{sec:recursive-results}
RQ1 and RQ2 show that learned rules accelerate search within a single generation. We now test cross-generation recursion ($P_1 \rightarrow P_2$ vs.\ $P_0 \rightarrow P_2$): given identical new experience, does updating from a learned parent policy $P_1$ yield a stronger successor than rewriting from unlearned $P_0$?

\begin{figure*}[!t]\centering
\includegraphics[width=.96\textwidth]{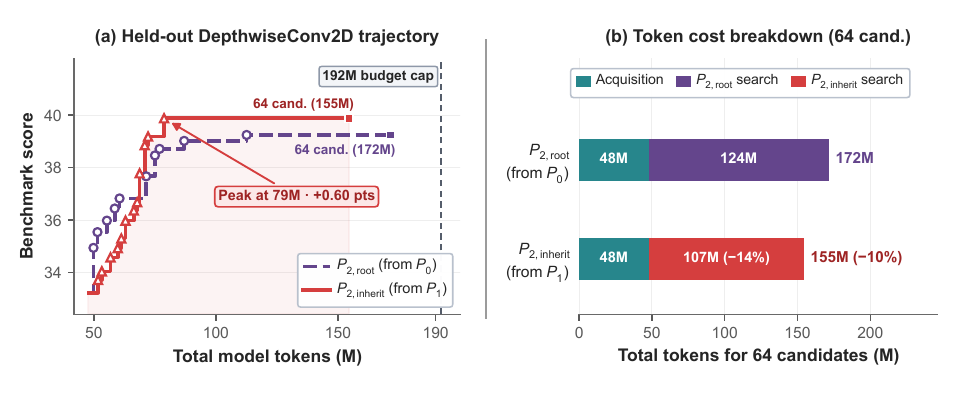}
\caption{\textbf{Parent-policy inheritance improves successor score and token efficiency on held-out DepthwiseConv2D.} (a)~Retained-kernel score trajectories of root rewrite ($P_{2,\mathrm{root}}$) vs.\ parent inheritance ($P_{2,\mathrm{inherit}}$) under identical QuantMatmul feedback and a 192M-token ceiling; markers denote accepted promotions. (b)~Upfront acquisition vs.\ deployment search token breakdown across 64 candidates (summary metrics in \tabref{tab:recursive-final}).}
\label{fig:rq3-inheritance}
\end{figure*}

\begin{table}[!t]\centering
\caption{\textbf{Parent-policy inheritance on held-out DepthwiseConv2D.} Comparison of root rewriting ($P_{2,\mathrm{root}}$, from $P_0$) and parent inheritance ($P_{2,\mathrm{inherit}}$, from $P_1$) across 64 candidates within the 192M ceiling. Peak reports total tokens and promotions at the best incumbent; $\Delta S$ reports paired benchmark gain (5/5 wins in both ABBA orders).}
\label{tab:recursive-final}
{\datatable\begin{tabularx}{\columnwidth}{L{.36\columnwidth}|YY}\toprule
\rowcolor{tblhead}\textbf{Metric} & \thcell{\textbf{Rewrite}\\\textbf{($P_{2,\mathrm{root}}$)}} & \thcell{\textbf{Inherit}\\\textbf{($P_{2,\mathrm{inherit}}$)}}\\\midrule
Candidates & 64 & 64\\
\rowcolor{tblstripe}Acquisition (M) & 48 & 48\\
Search cost (M) & 124 & \textbf{107 ($-$14\%)}\\
\rowcolor{tblstripe}Total cost (M) & 172 & \textbf{155 ($-$10\%)}\\
Peak (M, prom.) & 113M (10) & \textbf{79M (12)}\\\midrule
Score gain ($\Delta S$) & --- & \textbf{+0.60 (5/5)}\\\bottomrule
\end{tabularx}}
\end{table}

\paragraph{Controlled inheritance protocol.}
We freeze a shared feedback package of 16 QuantMatmul attempts generated under $P_1$ (32M tokens) and invoke the outer updater twice with identical feedback, memory, prompt schema, and 4M-token budget cap, varying only the starting policy ($P_1 \rightarrow P_{2,\mathrm{inherit}}$ vs.\ $P_0 \rightarrow P_{2,\mathrm{root}}$). Accounting for original learning (16M), shared feedback (32M), and the updater call, each frozen successor carries 48M acquisition tokens before deployment on held-out DepthwiseConv2D---an operator absent from both initial development and QuantMatmul feedback---within a 192M-token ceiling.

\paragraph{Higher kernel quality at lower search cost.}
Both successors complete 64 candidates well within budget (\tabref{tab:recursive-final}). Inheriting $P_1$ achieves a \textbf{+0.60-point benchmark advantage} over root rewriting (5/5 paired wins in both timing orders) while cutting deployment search tokens by \textbf{14\%} (107M vs.\ 124M) and total tokens by \textbf{10\%} (155M vs.\ 172M). As \figrefsub{fig:rq3-inheritance}{a} illustrates, $P_{2,\mathrm{inherit}}$ also converges much faster: it completes 12 promotions and peaks at 79M total tokens (just 31M deployment tokens), whereas $P_{2,\mathrm{root}}$ climbs through 10 promotions and requires 113M total tokens to reach a lower plateau.

\paragraph{Why parent inheritance transfers---and observed scope.}
Inspecting the two frozen $P_2$ rule sets clarifies the mechanism behind cross-operator transfer:
\begin{list}{{\color{figureaccent}\raisebox{0.15ex}{$\scriptstyle\bullet$}}}{%
  \setlength{\topsep}{2.5pt}\setlength{\partopsep}{0pt}\setlength{\itemsep}{2pt}%
  \setlength{\parsep}{0pt}\setlength{\leftmargin}{1.1em}\setlength{\labelsep}{0.45em}\setlength{\labelwidth}{0.5em}}
\item \textbf{Root rewrite ($P_{2,\mathrm{root}}$).} Seeing only the new QuantMatmul traces, all six proposal rules over-specialize narrowly to INT8 matrix-multiplication shapes (such as ragged $K/N$ padding and $M=1$ decode).
\item \textbf{Parent inheritance ($P_{2,\mathrm{inherit}}$).} The updated policy integrates the QuantMatmul lessons while preserving general cross-operator structural priors from $P_1$---on-chip buffer bounds, contiguous vector grouping, hardware conversion constraints, and residency guards against repeating unprofitable layouts.
\end{list}
At the per-input level, strong 1.2--1.55$\times$ speedups on compute-intensive shapes drive the +0.60 benchmark gain, while lightweight shapes show slight trade-offs for an $\approx$1.00$\times$ unweighted geometric mean.

Across the full four-cell matrix spanning two updater replicates on held-out DepthwiseConv2D and fused quantized SwiGLU, Replicate~2 favors inheritance on both operators (+0.60 with full 64-candidate logs and +1.19 points), whereas Replicate~1 shows negative variance ($-4.26$ and $-5.28$ points; \appref{app:successor}). Inheriting broad cross-operator priors thus improves expected transfer quality, while stabilizing updater variance remains an open challenge.

\findingbox{RQ3 Key Finding}{\begin{findinglist}
\item \textbf{Higher quality at lower cost:} Under identical feedback and update compute, inheriting parent $P_1$ beats rewriting from $P_0$ on held-out DepthwiseConv2D (\textbf{+0.60 pts}, \textbf{14\% fewer} search / \textbf{10\% fewer} total tokens).
\item \textbf{Faster convergence:} Retaining broad cross-operator priors prevents narrow overfitting and reaches a higher peak earlier (\textbf{79M vs.\ 113M} tokens).
\end{findinglist}}

\section{Case Study: KDA Kernel Optimization on Real Workloads}
\label{sec:kda-case}
\begin{figure}[!t]
\centering
\includegraphics[width=\columnwidth]{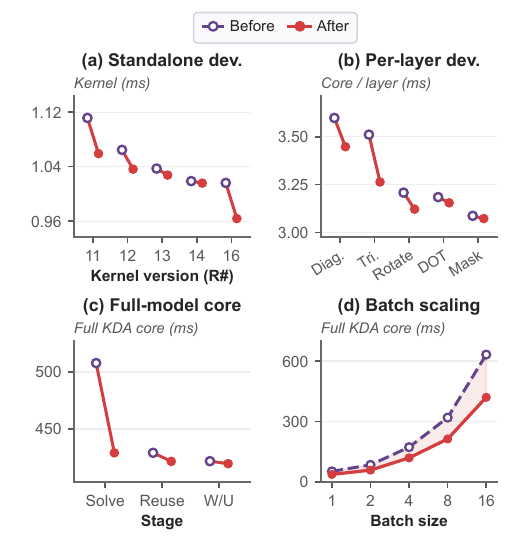}
\caption{\textbf{Progressive KDA kernel improvements and batch scaling.} In (a)--(c), each left-to-right slope links an independently timed parent (\emph{Before}, open) to its child kernel (\emph{After}, filled) across (a) standalone operator kernel versions, (b) per-layer real-workload core kernel versions, and (c) full-model KDA core stages at batch 16; (d) compares the baseline (\emph{Before}) vs.\ final full-model KDA core (\emph{After}) across batch sizes 1--16.}
\label{fig:kda-process}
\end{figure}

\begin{figure}[!b]
\centering
\includegraphics[width=\columnwidth]{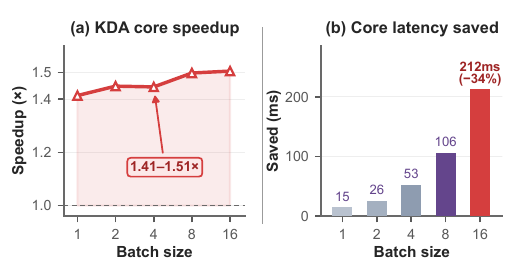}
\caption{\textbf{Full-model KDA core speedup and latency savings across batch sizes.} Evaluated via full-model KDA core replay on captured prefix-resume workloads (batch sizes 1--16; \tabref{tab:kda-latencies}): (a)~speedup over baseline and (b)~absolute KDA core latency saved.}
\label{fig:kda-deployment}
\end{figure}

To test whether evidence-guided inner-loop refinement transfers beyond standalone benchmarks, we apply it to Kimi Delta Attention (KDA)~\citep{kimi2025linear} kernels evaluated on our target AI accelerator across standalone prefix-resume inputs and captured multi-head serving workloads. Captured inputs reuse a long cached prefix and process multi-thousand-token resume blocks across batch sizes 1--16. Across standalone development, per-layer refinement, and full-model core replay, optimization follows the shifting bottleneck: first exposing parallelism across recurrent chunks, next optimizing the solve path exercised by real inputs, and finally preserving on-chip reuse across trailing projections (\figref{fig:kda-process} and \figref{fig:kda-deployment}).

\subsection{From Sequential Recurrence to Interleaved Summaries}
In the initial standalone operator study, splitting head--segment tasks na\"ively forces each worker to replay its full prefix, introducing redundant work. Version R2 breaks this sequential dependency by summarizing each segment as an affine state update (a linear state transition plus a local offset). Workers can then compute segment summaries in parallel, scan entry states per head, and emit outputs concurrently---cutting standalone operator latency by 24.2\%.

Once recurrence is parallelized, summary scheduling becomes the bottleneck. Subsequent kernel versions keep iterative matrix updates in FP32 accumulators while preparing coefficients in parallel (R11), write summaries directly to their consumer (R12), and interleave coefficient preparation with matrix updates inside a single chunk loop so operands stay on chip (R14 $\rightarrow$ R16; \tabref{tab:kda-decisions}). Summary latency drops from 261 to 205\,$\mu$s and standalone operator latency falls from 1.02 to 0.96\,ms, delivering a \textbf{1.53$\times$ cumulative speedup} over the original baseline (1.47 $\rightarrow$ 0.96\,ms).

By contrast, sibling R15 kept two passes (260.5 $\rightarrow$ 262.1\,$\mu$s) and was archived, while R16 also reached 1.54$\times$ on cold input.

\begin{table*}[!t]
\centering
\caption{\textbf{Key KDA kernel optimization decisions and paired latency gains.} Standalone timing measures one prefix-resume operator; full-model core timing accumulates all KDA core layers at batch 16.}
\label{tab:kda-decisions}
{\datatable
\begin{tabularx}{\textwidth}{L{.155\textwidth}|L{.115\textwidth}|L{.225\textwidth}|>{\raggedright\arraybackslash}X|c}
\toprule
\rowcolor{tblhead}\textbf{Decision} & \textbf{Scope} & \textbf{Bottleneck} & \textbf{Implementation Change} & \thcell{\textbf{Latency}\\\textbf{(ms)}}\\
\midrule
Joint summary & Standalone & Separate passes repeat setup & Interleave coeff.\ prep \& matrix updates in one loop (R14$\rightarrow$R16) & $1.02\rightarrow0.96$\\
\rowcolor{tblstripe}
Live block solve & Full core & 76.9\% chunks hit solve path & Split 64-row solve into two $32\times32$ inverses + block-matrix corr. & $508\rightarrow429$\\
Merged W/U & Full core & Split projections reload solve output & Fuse trailing key/value projections on chip & $422\rightarrow419.5$\\
\bottomrule
\end{tabularx}}
\end{table*}

\subsection{Real-Workload Refinement and Scaling}
Moving from standalone development to captured multi-head serving inputs exposes bottlenecks absent on synthetic shapes: real inputs enter the stable forward-substitution path on 76.9\% of head--chunk instances versus 0\% on same-shape synthetic inputs. Guided by stage profiling and replay diagnostics, three targeted structural edits reduce KDA core latency (\figrefsub{fig:kda-process}{b--c}, \tabref{tab:kda-decisions}): restricting reductions to strict lower-triangular indices and rotating head assignments balance per-layer work; splitting the 64-row triangular solve---isolated by replay as the dominant bottleneck (110\,ms potential savings vs.\ 0.02\,ms for first dot-product loading)---into two $32\times 32$ diagonal inverses plus a block-matrix correction cuts full-model KDA core latency by \textbf{15.5\%} (508 $\rightarrow$ 429\,ms); and reusing triangular operands on chip while fusing the trailing key/value (W/U) projections removes solve-output reloads (429 $\rightarrow$ 419.5\,ms; full transition table in \appref{app:kda}).

Across batch sizes 1--16 on captured prefix-resume workloads, the optimized kernel sustains consistent full-model KDA core speedups over the baseline (\figref{fig:kda-deployment}): core replay latency drops from 52.0 to 36.8\,ms (1.41$\times$, $-$29.3\%) at batch 1 and from 632.1 to 419.8\,ms (1.51$\times$, $-$33.6\%, saving 212.3\,ms) at batch 16 (\tabref{tab:kda-latencies}). Across all accumulated optimizations, numerical validation confirms a bitwise-identical convolution cache, $2.25\times10^{-5}$ relative output L2 error, and $1.11\times10^{-6}$ FP32-state error; both the live block solver and final W/U fusion pass all FP64 and graph/eager verification checks, with merged W/U matching its immediate parent bitwise across all layers (\appref{app:kda}).

Hardware-grounded profiling and accuracy gating also filtered out plausible edits that failed end-to-end: R13 cut 91.8\% of coefficient-preparation instructions yet raised stage latency (389.3 $\rightarrow$ 393.5\,$\mu$s) under memory-bound execution, while a sparse-state variant gained 1.16$\times$ at an unacceptable 25.6\% L2 error. Likewise, standalone-tuned R2 gained 1.36$\times$ on development shapes yet dropped to 1.00$\times$ on real multi-head shapes and regressed 3.9\% on cold single-request input, underscoring why real-workload replay is essential (\appref{app:kda-diagnostics}).

\findingbox{Case Study Key Finding}{\begin{findinglist}
\item \textbf{Standalone \& core kernel speedup:} Evidence-guided segment-parallel recurrence, block-solve decomposition, and on-chip reuse accelerate the standalone KDA operator by \textbf{1.53$\times$} (1.47 $\rightarrow$ 0.96\,ms) and the full-model KDA core by \textbf{1.41--1.51$\times$} across batch sizes 1--16 (saving \textbf{212.3\,ms}, or \textbf{33.6\%}, at batch 16).
\item \textbf{Numerical fidelity:} Retained structural edits preserve tight numerical precision (\textbf{$2.25\times10^{-5}$} relative output L2 error, \textbf{$1.11\times10^{-6}$} FP32-state error, bitwise-identical convolution cache) and pass full FP64 and graph/eager checks with bitwise-identical final W/U fusion.
\end{findinglist}}

\section{Related Work}
\paragraph{Automated kernel generation and evaluation.}
KernelBench, MultiKernelBench, and KernelCraft benchmark LLM-generated kernels across GPU and specialized accelerator workloads \citep{ouyang2025kernelbench,wen2025multikernelbench,nie2026kernelcraft}. Prior optimization systems leverage compiler interfaces, cross-platform synthesis, and hierarchical diagnostics \citep{ye2026cake,du2025akgkernelagent,chen2026compilerdiagnosis}, alongside hardware profiling feedback, expert guidance, reinforcement learning, and evolutionary search \citep{zhang2025cudaforge,han2026egg,poddar2026kernelopt,liao2025kernelevolve,li2025cudal1,dai2026cudaagent}. On specialized AI accelerators with tight on-chip storage and explicit cross-stage synchronization, uncosted tuning obscures true search efficiency; our evaluation complements prior work by charging full policy acquisition inside matched token budgets with paired ABBA hardware timing and per-input mechanism attribution.

\paragraph{Experience reuse and adaptive search.}
Recent coding agents evolve algorithms and kernels iteratively, restructure multi-agent teams at plateaus, or pursue goal-driven optimization loops \citep{novikov2025alphaevolve,chen2026forgekernel,cao2026eat,chen2026justgoal}. Across broader agentic improvement methods, Self-Refine critiques and revises an output iteratively on the same task \citep{madaan2023selfrefine}, Reflexion retains verbal reflections in episodic memory across trials \citep{shinn2023reflexion}, GEPA evolves prompts from execution traces \citep{agrawal2025gepa}, and KernelFoundry co-evolves kernels and meta-prompts \citep{wiedemann2026kernelfoundry}. RSI-Kernel explicitly separates accepted implementations, structured mechanism evidence, and frozen conditional policies to enable controlled ablations of search state, cross-operator transfer, and policy inheritance.

\paragraph{Recursive self-improvement.}
Automated Design of Agentic Systems, the Darwin G\"odel Machine, and HyperAgents explore self-modifying agent programs \citep{hu2024adas,zhang2025dgm,zhang2026hyperagents}, while harness-evolution studies evaluate modified agents on held-out tasks under comparable inference budgets \citep{wang2026harnesseval}. RSI-Kernel operationalizes recursion at the policy level, testing whether inherited parent rules improve both the construction and search efficiency of next-generation optimizers under fixed feedback.

\section{Discussion and Conclusion}
\label{sec:conclusion}
RSI-Kernel demonstrates that decoupling executable kernels, structured mechanism evidence, and frozen conditional policies lets optimization compute improve both target kernels and future optimizers. Across AI accelerator benchmarks and a real-workload attention case study, our experiments establish three takeaways:
\begin{list}{{\color{figureaccent}\raisebox{0.15ex}{$\scriptstyle\bullet$}}}{%
  \setlength{\topsep}{3pt}\setlength{\partopsep}{0pt}\setlength{\itemsep}{3pt}%
  \setlength{\parsep}{0pt}\setlength{\leftmargin}{1.1em}\setlength{\labelsep}{0.45em}\setlength{\labelwidth}{0.5em}}
\item \textbf{Structured state and learned policies deliver equal-budget gains.} Charging the full 16M-token learning cost upfront, RSI-Kernel outperforms persistent Codex CLI (+3.01 pts) and native \texttt{/goal} (+4.07 pts) on QuantMatmul; controlled ablations confirm independent gains from learned policies (+4.27 pts on held-out fused add--norm--quant) and evidence-guided replanning.
\item \textbf{Extended search and explicit rules break deep plateaus.} Scaling search to 500 versions on 4-bit weight matmul uncovers 15 post-v64 structural promotions (+10.19 pts, 2.42--2.60$\times$), while explicit rules cut plateau-escape cost by 6$\times$. On real-workload KDA kernels, the same workflow accelerates the standalone operator by 1.53$\times$ and full-model core by 1.41--1.51$\times$ ($-$212.3\,ms, or 33.6\%, at batch 16).
\item \textbf{Parent inheritance transfers cross-operator priors.} On held-out DepthwiseConv2D under identical QuantMatmul feedback, initializing $P_2$ from learned $P_1$ rather than $P_0$ raises score by +0.60 pts while cutting total tokens by 10\% (14\% fewer search tokens), preserving broad structural priors against narrow overfitting.
\end{list}

\paragraph{Limitations.}
High-budget kernel searches are computationally expensive, so our controlled evaluations focus on a single AI accelerator family with one to two independent policy-construction replicates per held-out task. Because stochastic trajectories introduce run-to-run variance across successor constructions (\appref{app:successor}), reducing updater variance and validating deeper recursion ($P_1 \rightarrow P_2 \rightarrow P_3$) across diverse accelerator architectures remain important future work.

\clearpage
\bibliography{references_release}

\begin{thebibliography}{25}
\providecommand{\natexlab}[1]{#1}

\bibitem[{Agrawal et~al.(2026)Agrawal, Tan, Soylu, Ziems, Khare, Opsahl-Ong, Singhvi, Shandilya, Ryan, Jiang, Potts, Sen, Dimakis, Stoica, Klein, Zaharia, and Khattab}]{agrawal2025gepa}
Lakshya~A Agrawal, Shangyin Tan, Dilara Soylu, Noah Ziems, Rishi Khare, Krista Opsahl-Ong, Arnav Singhvi, Herumb Shandilya, Michael~J Ryan, Meng Jiang, Christopher Potts, Koushik Sen, Alex Dimakis, Ion Stoica, Dan Klein, Matei Zaharia, and Omar Khattab. 2026.
\newblock \href {https://proceedings.iclr.cc/paper_files/paper/2026/hash/0e9e708b6f48e14fd0ac29e167413f76-Abstract-Conference.html} {{GEPA}: Reflective prompt evolution can outperform reinforcement learning}.
\newblock In \emph{International Conference on Learning Representations}.

\bibitem[{Cao et~al.(2026)Cao, Mao, Li, Gonzalez, and Stoica}]{cao2026eat}
Shiyi Cao, Ziming Mao, Dacheng Li, Joseph~E. Gonzalez, and Ion Stoica. 2026.
\newblock \href {https://neurips.cc/virtual/2026/poster/153181} {Evolving agent teams}.
\newblock In \emph{Advances in Neural Information Processing Systems}.

\bibitem[{Chen et~al.(2026{\natexlab{a}})Chen, Zhao, Zhan, Wang, Chen, Feng, Zhou, Shen, Wang, Sheng, Wei, Ding, Huang, and Gao}]{chen2026compilerdiagnosis}
Dongjie Chen, Ping Zhao, Bohua Zhan, Yulong Wang, Shushu Chen, Liangjun Feng, Hao Zhou, Min Shen, Linmu Wang, Weijia Sheng, Xiangyu Wei, Weijie Ding, Jianhui Huang, and Yaoqing Gao. 2026{\natexlab{a}}.
\newblock \href {https://arxiv.org/abs/2607.23089} {{Compiler-Grounded Hierarchical Diagnosis for LLM-Based Triton Kernel Optimization}}.
\newblock \emph{Preprint}, arXiv:2607.23089.

\bibitem[{Chen et~al.(2026{\natexlab{b}})Chen, Peng, Zheng, Zhu, Xiang, Li, Li, Deng, Sun, He, Li, Shen, Gan, Li, Han, and Liu}]{chen2026forgekernel}
Yaojian Chen, Dazhi Peng, Yiyun Zheng, Zhui Zhu, Shengye Xiang, Leshan Li, Zhen Li, Xianglong Deng, Haojun Sun, Qingfeng He, Shangzhan Li, Yifei Shen, Lin Gan, Yuxuan Li, Xu~Han, and Zhiyuan Liu. 2026{\natexlab{b}}.
\newblock \href {https://arxiv.org/abs/2611.04998} {{ForgeKernel: Self-Evolving Kernels Catching and Surpassing Experts and Agents}}.
\newblock \emph{Preprint}, arXiv:2611.04998.

\bibitem[{Chen et~al.(2026{\natexlab{c}})Chen, Peng, Zhu, Li, Sun, Zheng, He, Li, Deng, Shen, Xiang, Li, Gan, Li, Han, and Liu}]{chen2026justgoal}
Yaojian Chen, Dazhi Peng, Zhui Zhu, Leshan Li, Haojun Sun, Yiyun Zheng, Qingfeng He, Shangzhan Li, Xianglong Deng, Yifei Shen, Shengye Xiang, Zhen Li, Lin Gan, Yuxuan Li, Xu~Han, and Zhiyuan Liu. 2026{\natexlab{c}}.
\newblock \href {https://arxiv.org/abs/2610.36434} {{JustGoal: With Only a Goal, the AI Baseline Is Above the Expert Kernels}}.
\newblock \emph{Preprint}, arXiv:2610.36434.

\bibitem[{Dai et~al.(2026)Dai, Wu, Yu, Gao, Li, Jiang, Lou, Song, Yu, Chen, Ma, Zhang, Liu, Wang, Liu, and Zhou}]{dai2026cudaagent}
Weinan Dai, Hanlin Wu, Qiying Yu, Huan-ang Gao, Jiahao Li, Chengquan Jiang, Weiqiang Lou, Yufan Song, Hongli Yu, Jiaze Chen, Wei-Ying Ma, Ya-Qin Zhang, Jingjing Liu, Mingxuan Wang, Xin Liu, and Hao Zhou. 2026.
\newblock \href {https://arxiv.org/abs/2602.24286} {{CUDA Agent: Large-Scale Agentic RL for High-Performance CUDA Kernel Generation}}.
\newblock \emph{Preprint}, arXiv:2602.24286.

\bibitem[{Du et~al.(2025)Du, Yuan, Zhang, Yi, Hu, Chen, Zhu, Zheng, Zou, Chang, Zheng, Ye, Liu, Li, Zhang, Deng, Hu, Jin, and Zhao}]{du2025akgkernelagent}
Jinye Du, Quan Yuan, Zuyao Zhang, Yanzhi Yi, Jiahui Hu, Wangyi Chen, Yiyang Zhu, Qishui Zheng, Wenxiang Zou, Xiangyu Chang, Zuohe Zheng, Zichun Ye, Chao Liu, Shanni Li, Renwei Zhang, Yiping Deng, Xinwei Hu, Xuefeng Jin, and Jie Zhao. 2025.
\newblock \href {https://arxiv.org/abs/2512.23424} {{AKG kernel Agent: A Multi-Agent Framework for Cross-Platform Kernel Synthesis}}.
\newblock \emph{Preprint}, arXiv:2512.23424.

\bibitem[{Han et~al.(2026)Han, Fan, Jiang, Xu, Xie, Zhang, Zhu, and Zhang}]{han2026egg}
Yaochen Han, Ke~Fan, Hongxu Jiang, Wanqi Xu, Weiyu Xie, Runhua Zhang, Chenhui Zhu, and Yixiang Zhang. 2026.
\newblock \href {https://proceedings.mlr.press/v306/han26h.html} {{EGG}: An expert-guided agent framework for kernel generation}.
\newblock In \emph{Proceedings of the 43rd International Conference on Machine Learning}, volume 306 of \emph{Proceedings of Machine Learning Research}, pages 39691--39720. PMLR.

\bibitem[{Hu et~al.(2025)Hu, Lu, and Clune}]{hu2024adas}
Shengran Hu, Cong Lu, and Jeff Clune. 2025.
\newblock \href {https://openreview.net/forum?id=t9U3LW7JVX} {{Automated Design of Agentic Systems}}.
\newblock In \emph{International Conference on Learning Representations}.

\bibitem[{{Kimi Team}(2025)}]{kimi2025linear}
{Kimi Team}. 2025.
\newblock \href {https://arxiv.org/abs/2510.26692} {{Kimi Linear}: An expressive, efficient attention architecture}.
\newblock \emph{Preprint}, arXiv:2510.26692.

\bibitem[{Li et~al.(2026)Li, Sun, Wang, Li, and Shum}]{li2025cudal1}
Xiaoya Li, Xiaofei Sun, Albert Wang, Jiwei Li, and Chris Shum. 2026.
\newblock \href {https://proceedings.iclr.cc/paper_files/paper/2026/hash/c94bbbef466ab1b2cfa100e41413b3a8-Abstract-Conference.html} {{CUDA-L1}: Improving {CUDA} optimization via contrastive reinforcement learning}.
\newblock In \emph{International Conference on Learning Representations}.

\bibitem[{Liao et~al.(2026)Liao, Qin, Wang, Golden, Kuchnik, Yetim, Xiao, Ang, Fu, He, Hsia, Jiang, Levenstein, Li, Li, Mathews, Puvvada, Shi, Yan, Yu, Pashkevich, Steiner, Wu, and Liu}]{liao2025kernelevolve}
Gang Liao, Hongsen Qin, Ying Wang, Alicia Golden, Michael Kuchnik, Yavuz Yetim, Ruichao Xiao, Jia~Jiunn Ang, Chunli Fu, Yihan He, Samuel Hsia, Zewei Jiang, Roman Levenstein, Dianshi Li, Liyuan Li, Ajit Mathews, Varna Puvvada, Feng Shi, Nathan Yan, and 5 others. 2026.
\newblock \href {https://doi.org/10.1109/ISCA66397.2026.00063} {{KernelEvolve}: Scaling agentic kernel coding for heterogeneous {AI} accelerators at {Meta}}.
\newblock In \emph{Proceedings of the 53rd Annual International Symposium on Computer Architecture (ISCA)}, pages 733--747.

\bibitem[{Madaan et~al.(2023)Madaan, Tandon, Gupta, Hallinan, Gao, Wiegreffe, Alon, Dziri, Prabhumoye, Yang, Gupta, Majumder, Hermann, Welleck, Yazdanbakhsh, and Clark}]{madaan2023selfrefine}
Aman Madaan, Niket Tandon, Prakhar Gupta, Skyler Hallinan, Luyu Gao, Sarah Wiegreffe, Uri Alon, Nouha Dziri, Shrimai Prabhumoye, Yiming Yang, Shashank Gupta, Bodhisattwa~Prasad Majumder, Katherine Hermann, Sean Welleck, Amir Yazdanbakhsh, and Peter Clark. 2023.
\newblock \href {https://proceedings.neurips.cc/paper_files/paper/2023/hash/91edff07232fb1b55a505a9e9f6c0ff3-Abstract-Conference.html} {{Self-Refine: Iterative Refinement with Self-Feedback}}.
\newblock In \emph{Advances in Neural Information Processing Systems}, volume~36.

\bibitem[{Nie et~al.(2026)Nie, Wu, Lai, Cao, Zhang, Lou, Wang, Cheng, Jones, Mullins, Antonova, and Zhao}]{nie2026kernelcraft}
Jiayi Nie, Haoran Wu, Yao Lai, Zeyu Cao, Cheng Zhang, Binglei Lou, Erwei Wang, Jianyi Cheng, Timothy~M. Jones, Robert~D. Mullins, Rika Antonova, and Yiren Zhao. 2026.
\newblock \href {https://proceedings.mlr.press/v306/nie26c.html} {{KernelCraft}: Benchmarking for agentic close-to-metal kernel generation on emerging hardware}.
\newblock In \emph{Proceedings of the 43rd International Conference on Machine Learning}, volume 306 of \emph{Proceedings of Machine Learning Research}, pages 93070--93121. PMLR.

\bibitem[{Novikov et~al.(2025)Novikov, V{\~u}, Eisenberger, Dupont, Huang, Wagner, Shirobokov, Kozlovskii, Ruiz, Mehrabian, Kumar, See, Chaudhuri, Holland, Davies, Nowozin, Kohli, and Balog}]{novikov2025alphaevolve}
Alexander Novikov, Ng{\^a}n V{\~u}, Marvin Eisenberger, Emilien Dupont, Po-Sen Huang, Adam~Zsolt Wagner, Sergey Shirobokov, Borislav Kozlovskii, Francisco J.~R. Ruiz, Abbas Mehrabian, M.~Pawan Kumar, Abigail See, Swarat Chaudhuri, George Holland, Alex Davies, Sebastian Nowozin, Pushmeet Kohli, and Matej Balog. 2025.
\newblock \href {https://arxiv.org/abs/2506.13131} {{AlphaEvolve: A coding agent for scientific and algorithmic discovery}}.
\newblock \emph{Preprint}, arXiv:2506.13131.

\bibitem[{Ouyang et~al.(2025)Ouyang, Guo, Arora, Zhang, Hu, R{\'e}, and Mirhoseini}]{ouyang2025kernelbench}
Anne Ouyang, Simon Guo, Simran Arora, Alex~L. Zhang, William Hu, Christopher R{\'e}, and Azalia Mirhoseini. 2025.
\newblock \href {https://proceedings.mlr.press/v267/ouyang25a.html} {{KernelBench}: Can {LLMs} write efficient {GPU} kernels?}
\newblock In \emph{Proceedings of the 42nd International Conference on Machine Learning}, volume 267 of \emph{Proceedings of Machine Learning Research}, pages 47356--47415. PMLR.

\bibitem[{Poddar et~al.(2026)Poddar, Prasad, Samanta, Chakraborty, Goyal, and Rathaur}]{poddar2026kernelopt}
Aheli Poddar, Sanskar Prasad, Arindam Samanta, Subha Chakraborty, Vishal Goyal, and Rohit~Singh Rathaur. 2026.
\newblock \href {https://arxiv.org/abs/2609.30059} {{KernelOPT: Dispatch-Aware Agentic Search for GPU Kernel Optimization}}.
\newblock \emph{Preprint}, arXiv:2609.30059.

\bibitem[{Shinn et~al.(2023)Shinn, Cassano, Gopinath, Narasimhan, and Yao}]{shinn2023reflexion}
Noah Shinn, Federico Cassano, Ashwin Gopinath, Karthik Narasimhan, and Shunyu Yao. 2023.
\newblock \href {https://proceedings.neurips.cc/paper/2023/hash/1b44b878bb782e6954cd888628510e90-Abstract-Conference.html} {{Reflexion: Language Agents with Verbal Reinforcement Learning}}.
\newblock In \emph{Advances in Neural Information Processing Systems}, volume~36.

\bibitem[{Wang et~al.(2026)Wang, Zhu, Hu, Yuan, Chen, Senthil, Hajishirzi, Tsvetkov, Smith, Dasigi, and Xiao}]{wang2026harnesseval}
Yike Wang, Huaisheng Zhu, Zhengyu Hu, Yige Yuan, Zhengyu Chen, Shakti Senthil, Hannaneh Hajishirzi, Yulia Tsvetkov, Noah~A. Smith, Pradeep Dasigi, and Teng Xiao. 2026.
\newblock \href {https://arxiv.org/abs/2607.12227} {{Rethinking the Evaluation of Harness Evolution for Agents}}.
\newblock \emph{Preprint}, arXiv:2607.12227.

\bibitem[{Wen et~al.(2026)Wen, Zhang, Li, Liu, Xie, and Zhang}]{wen2025multikernelbench}
Zhongzhen Wen, Yinghui Zhang, Zhong Li, Zhongxin Liu, Linna Xie, and Tian Zhang. 2026.
\newblock \href {https://doi.org/10.1145/3832783.3837460} {{MultiKernelBench}: A multi-platform benchmark for kernel generation}.
\newblock In \emph{Proceedings of the 41st IEEE/ACM International Conference on Automated Software Engineering (ASE)}, pages 2076--2088.

\bibitem[{Wiedemann et~al.(2026)Wiedemann, Leboutet, Paulitsch, Wofk, and Ummenhofer}]{wiedemann2026kernelfoundry}
Nina Wiedemann, Quentin Leboutet, Michael Paulitsch, Diana Wofk, and Benjamin Ummenhofer. 2026.
\newblock \href {https://proceedings.mlr.press/v306/wiedemann26a.html} {{KernelFoundry}: Hardware-aware evolutionary {GPU} kernel optimization}.
\newblock In \emph{Proceedings of the 43rd International Conference on Machine Learning}, volume 306 of \emph{Proceedings of Machine Learning Research}, pages 134923--134945. PMLR.

\bibitem[{Ye et~al.(2026)Ye, Huang, Jin, Hou, Shao, Yu, Chen, Cowan, Cao, Xing, Chen, Grover, Chen, and Ceze}]{ye2026cake}
Zihao Ye, Yingyi Huang, Hongyi Jin, Bohan Hou, Junru Shao, Zhongming Yu, Jinqi Chen, Meghan Cowan, Shiyi Cao, Shanli Xing, Hanfeng Chen, Vinod Grover, Tianqi Chen, and Luis Ceze. 2026.
\newblock \href {https://arxiv.org/abs/2608.12629} {{CAKE: Compiler-Agent Co-Design for Frontier Kernel Evolution}}.
\newblock \emph{Preprint}, arXiv:2608.12629.

\bibitem[{Zhang et~al.(2026{\natexlab{a}})Zhang, Hu, Lu, Lange, and Clune}]{zhang2025dgm}
Jenny Zhang, Shengran Hu, Cong Lu, Robert Lange, and Jeff Clune. 2026{\natexlab{a}}.
\newblock \href {https://openreview.net/forum?id=pUpzQZTvGY} {{Darwin G{\"o}del Machine: Open-Ended Evolution of Self-Improving Agents}}.
\newblock In \emph{International Conference on Learning Representations}.

\bibitem[{Zhang et~al.(2026{\natexlab{b}})Zhang, Zhao, Yang, Foerster, Clune, Jiang, Devlin, and Shavrina}]{zhang2026hyperagents}
Jenny Zhang, Bingchen Zhao, Wannan Yang, Jakob Foerster, Jeff Clune, Minqi Jiang, Sam Devlin, and Tatiana Shavrina. 2026{\natexlab{b}}.
\newblock \href {https://neurips.cc/virtual/2026/poster/153670} {{HyperAgents}}.
\newblock In \emph{Advances in Neural Information Processing Systems}.

\bibitem[{Zhang et~al.(2025)Zhang, Wang, Li, Luo, Hong, and Ding}]{zhang2025cudaforge}
Zijian Zhang, Rong Wang, Shiyang Li, Yuebo Luo, Mingyi Hong, and Caiwen Ding. 2025.
\newblock \href {https://arxiv.org/abs/2511.01884} {{CudaForge: An Agent Framework with Hardware Feedback for CUDA Kernel Optimization}}.
\newblock \emph{Preprint}, arXiv:2511.01884.

\end{thebibliography}
\clearpage\onecolumn
\renewcommand{\topfraction}{.92}
\renewcommand{\bottomfraction}{.85}
\renewcommand{\textfraction}{.05}
\renewcommand{\floatpagefraction}{.85}
\setcounter{topnumber}{4}
\setcounter{bottomnumber}{3}
\setcounter{totalnumber}{6}
\makeatletter
\setlength{\@fptop}{0pt}
\setlength{\@fpsep}{12pt}
\setlength{\@fpbot}{0pt plus 1fil}
\makeatother
\appendix
\printappendixheader
\begin{tcolorbox}[
  enhanced,
  colback=LongCatMint,
  colframe=LongCatGreen!45!gray!32!white,
  boxrule=0.55pt,
  arc=7pt,
  left=12pt,
  right=12pt,
  top=8pt,
  bottom=8pt,
  boxsep=0pt,
  before skip=0pt,
  after skip=12pt
]
{\sffamily\bfseries\fontsize{10}{12}\selectfont\color{authorink}Appendix Guide}\hspace{0.55em}{\fontsize{9}{11.5}\selectfont\color{affilink}Implementation records, token accounting, per-order timings, and validation logs by section.}\par
\vspace{5.5pt}
{\color{LongCatGreen!45!gray!28!white}\hrule height 0.45pt}
\vspace{5.5pt}
{\fontsize{9}{11.8}\selectfont\renewcommand{\arraystretch}{1.24}\setlength{\tabcolsep}{0pt}%
\begin{tabularx}{\linewidth}{L{.255\linewidth}@{\hspace{10pt}}>{\raggedright\arraybackslash}X}
\appref{app:policy}--\appref{app:inventory} & \textbf{Setup \& Method.} Frozen 16-rule catalog, controlled experimental units, score aggregation and latency metrics, and exact per-order verification records.\\
\appref{app:costs}--\appref{app:repeated-searches} & \textbf{RQ1 Details.} Exact acquisition costs, budget selection, per-order timing tables, and independent QuantMatmul rediscovery.\\
\appref{app:routes}--\appref{app:fork} & \textbf{RQ2 Details.} Post-plateau hardware mechanisms, cross-device retests, three-backbone comparison, and QuantMatmul shared-plateau trace.\\
\appref{app:successor} & \textbf{RQ3 Details.} Successor serialization contract and complete four-cell multi-replicate matrix across DepthwiseConv2D and fused quantized SwiGLU.\\
\appref{app:kda} & \textbf{KDA Case Study Details.} Kernel timing scopes, optimization lineage, diagnostic filtering, and numerical accuracy validation.
\end{tabularx}}
\end{tcolorbox}

\section{Implementation and Frozen Policy Catalog}
\label{app:policy}

\subsection{Implementation and State Persistence}
\label{app:policy-state}
RSI-Kernel records each candidate's parent kernel version, compiled artifact, numerical check, and paired hardware timing before promotion. Across the decoupled persistent state $(K, M, P_g)$, the accepted kernel $K$ holds executable state, mechanism evidence $M$ maps prior edits to per-input outcomes, and the frozen policy $P_g$ supplies conditional search rules. Every promotion updates the retained kernel $K$, while rejected candidates still enrich $M$ for subsequent replanning.

\subsection{Development Split and Rule Synthesis}
\label{app:policy-synthesis}
\paragraph{Development and held-out split.}
First-generation policy $P_1$ is learned from four $P_0$ attempts on each of ArgMax, Softmax, and UnsortedSegmentSum (12 development attempts plus one outer-updater call; exact learning cost 15,506,235 tokens across 22 calls, with 52,954 tokens for rule synthesis). Second-generation policies ($P_{2,\mathrm{inherit}}$ and $P_{2,\mathrm{root}}$) use 16 QuantMatmul attempts collected under $P_1$ (32,072,196 tokens). DepthwiseConv2D and fused quantized SwiGLU remain strictly held out from all development and feedback packages.

\paragraph{From development observations to conditional rules.}
Each development operator surfaces concrete failure modes: ArgMax exposes a compiler-rejected packed-key cast and a slower valid fallback; Softmax requires numerically stable max-shift normalization; UnsortedSegmentSum trades merge removal against extra metadata scans. The outer updater distills these traces into 16 reusable rules spanning proposal (P1--P4), diagnosis (D1--D6), and switching (W1--W6).

\subsection{Complete Frozen Policy Catalog (\texorpdfstring{$P_1$}{P1})}
\label{app:policy-catalog}
\tabref{tab:catalog} lists all 16 frozen conditional rules in learned policy $P_1$, formatted as observable conditions paired with concrete search actions or safeguards (cf.\ the representative subset in \tabref{tab:rule-examples}).

\begin{table}[!t]\centering
\caption{\textbf{The 16 frozen rules in learned policy $P_1$.} Paraphrased from the outer updater's output across proposal (P1--P4), diagnostic (D1--D6), and switching (W1--W6) categories in \emph{Condition $\rightarrow$ Action} form (cf.\ \tabref{tab:rule-examples}).}
\label{tab:catalog}
{\datatable\begin{tabularx}{\linewidth}{>{\bfseries}c|>{\raggedright\arraybackslash}X}\toprule
\rowcolor{tblhead}\textbf{Rule} & \textbf{Condition $\rightarrow$ Action}\\\midrule
\tblgroup{2}{Proposal Rules (P1--P4)}
P1 & An axis-by-column normalization panel fits in the on-chip buffer $\rightarrow$ keep the panel resident on chip and broadcast stable FP32 normalization statistics.\\
\rowcolor{tblstripe}P2 & Contiguous FP16 row pairs can be processed together $\rightarrow$ pack row pairs, widen into two planes, and mask partial packets before restoring interleaved output.\\
P3 & Contiguous rows share vector reduction and broadcast work $\rightarrow$ group rows, mask padded columns, and handle a single remaining row cleanly.\\
\rowcolor{tblstripe}P4 & A packed-key conversion is considered $\rightarrow$ verify packed-key and index bounds before applying a supported conversion, and preserve a full-width fallback.\\\midrule
\tblgroup{2}{Diagnostic Rules (D1--D6)}
D1 & Any candidate finishes evaluation $\rightarrow$ separate compiler rejection, numerical failure, slower valid execution, and promotion in source-bound records.\\
\rowcolor{tblstripe}D2 & A claimed fast path or schedule changes $\rightarrow$ verify agreement across host dispatch, device dispatch, aligned transfer sizes, buffer lifetimes, and launch geometry.\\
D3 & An edit touches reduction, normalization, or cast logic $\rightarrow$ preserve ordering, tie handling, and widening in ArgMax, stable normalization in Softmax, and required accumulation types.\\
\rowcolor{tblstripe}D4 & Exclusive column ownership introduces repeated key and index processing $\rightarrow$ keep the split reduction path.\\
D5 & Replacing a contiguous INT64 row routine is proposed $\rightarrow$ price multi-stage integer reductions and gathers before switching.\\
\rowcolor{tblstripe}D6 & Replacing short-row reduction with a packed integer tree is proposed $\rightarrow$ price padding, transpose, and gather overhead before switching.\\\midrule
\tblgroup{2}{Switching Rules (W1--W6)}
W1 & A narrow-column Softmax design is under iteration $\rightarrow$ use whole-operator timings to decide whether further iteration is warranted.\\
\rowcolor{tblstripe}W2 & Switching segment reduction to a grouped layout is considered $\rightarrow$ account for extra launches and both metadata scans before adopting it.\\
W3 & Assigning wide segment reductions to resident owners $\rightarrow$ price repeated source-row loads and list traversal before switching.\\
\rowcolor{tblstripe}W4 & Radix partitioning is considered $\rightarrow$ account for packing and rereading values, IDs, and descriptors before adopting it.\\
W5 & A fused path eliminates an intermediate $\rightarrow$ check the cost of filtering full-width indices and private lists before switching.\\
\rowcolor{tblstripe}W6 & A bounded tile, transfer, or dispatch repair exists $\rightarrow$ compare its implementation and validation cost against a broad rewrite.\\
\bottomrule\end{tabularx}}
\end{table}

\section{Controlled Comparisons and Measurement Protocol}
\label{app:inventory}
\tabref{tab:atlas} summarizes the controlled variables and measured outcomes across all benchmark evaluations. Throughout, we distinguish three experimental units: a \emph{kernel transition} (parent vs.\ promoted child), a \emph{search comparison} (fresh runs from identical seed $K_0$ and budget $B$), and a \emph{hardware retest} (rebuilding and timing a fixed kernel pair).

\begin{table}[htbp]\centering
\caption{\textbf{Controlled experimental design across RQs and supporting studies.}}
\label{tab:atlas}
{\datatable\begin{tabularx}{\linewidth}{L{.24\linewidth}|L{.35\linewidth}|>{\raggedright\arraybackslash}X}\toprule
\rowcolor{tblhead}\textbf{Study} & \textbf{Held fixed} & \textbf{Quantity measured}\\\midrule
RQ1: external baselines & Operator, seed $K_0$, model, evaluator, baseline token ceiling $B$ & RSI-Kernel vs.\ Persistent CLI and Native \texttt{/goal}\\
\rowcolor{tblstripe}RQ1: policy ablation & Task seed $K_0$ and memory $M_0$, full controller, model, evaluator, ceiling $B$ & Paired score gain $\Delta S$ ($P_1$ charged full acquisition)\\
RQ1: independent repeats & Operator and frozen policy; fresh search sessions & Rediscovery rate and crossed $P_1 \times P_0$ gains (16 cand.)\\
\rowcolor{tblstripe}RQ1: controller state & Operator, seed $K_0$, $P_0$, model, evaluator, 16 candidates & Restart vs.\ Best-only vs.\ Full controller terminal kernels\\
RQ2: extended search & Frozen policy within each run; paired parent--child retests & Post-plateau structural edits and per-input speedups\\
\rowcolor{tblstripe}RQ2: plateau intervention & Stalled kernel, history, 8 observations, diagnosis cost & Discovery speed under facts-only vs.\ explicit rules\\
RQ3: parent inheritance & New feedback, memory, updater, budget, held-out seed & Inherited ($P_1 \rightarrow P_{2,\mathrm{inherit}}$) vs.\ root-rewritten ($P_0 \rightarrow P_{2,\mathrm{root}}$)\\
\rowcolor{tblstripe}\appref{app:successor}: frozen parent & Same held-out seed, controller, model, evaluator & Reference frozen-$P_1$ prefix alongside $P_2$ arms\\
\appref{app:backbone}: backbone & GroupedMatmul seed, full controller, $P_0$, high effort, 50 candidates & Trajectory and terminal gain across Sol, Terra, Luna\\\bottomrule
\end{tabularx}}
\end{table}

\subsection{Paired Hardware Measurements and Benchmark Scoring}
\label{app:paired-measurements}
Each paired hardware comparison runs on a dedicated AI accelerator under an ABBA schedule (baseline, candidate, candidate, baseline) with five post-warmup repeats per shape in each block. A candidate is promoted only if it gains over 0.25 points and wins at least 4 of 5 repeats in both ABBA orders. Per-input speedup divides median baseline latency by median candidate latency within each order; \figref{fig:policy-inputs} and \figrefsub{fig:rq1-final}{b} plot order means, while the remaining ratio bar charts plot the conservative smaller order with whiskers spanning both orders.

Across each operator's 20 benchmark shapes, the composite score normalizes measured latency $T_i(K)$ against per-shape reference latency baselines, while assigning an identical fixed correctness contribution to every candidate passing compilation and independent FP64 verification. We report both the paired difference in composite score $\Delta S$ and the unweighted geometric-mean latency speedup $G=(\prod_{i=1}^{N} T_i(K_{\mathrm{ref}})/T_i(K))^{1/N}$ ($N=20$) alongside full 20-input latency ratio distributions. Inputs are displayed in a fixed paper-local order for each operator; all comparisons for a given operator share the same order.

\subsection{Exact Per-Order Endpoint Records}
\label{app:endpoint-records}
\begin{figure}[htbp]\centering
\includegraphics[width=\linewidth]{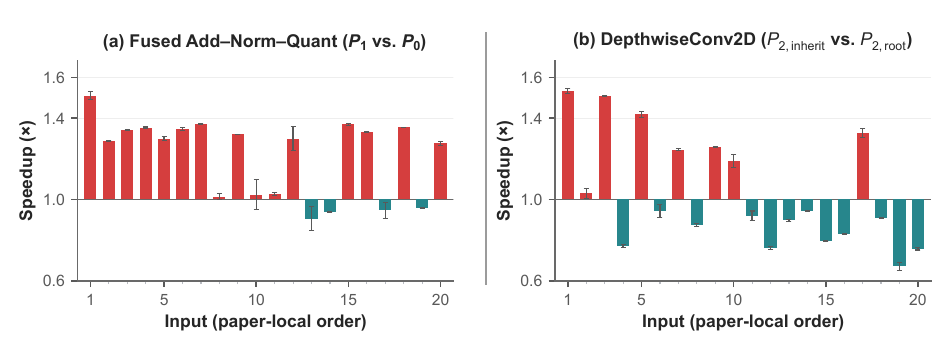}
\caption{\textbf{Full per-input latency ratios for the budget-selected policies.} Endpoint comparisons on all 20 benchmark shapes for (a) fused add--norm--quant ($P_0$ vs.\ frozen $P_1$, cf.\ \figref{fig:rq1-final}) and (b) DepthwiseConv2D replicate 2 ($P_{2,\mathrm{root}}$ vs.\ $P_{2,\mathrm{inherit}}$, cf.\ \figref{fig:rq3-inheritance}). Bars extend from $1\times$ to the mean latency ratio across both timing orders (ratios $>1\times$ favor the revised policy); whiskers span both orders.}
\label{fig:policy-inputs}
\end{figure}

\tabref{tab:new-case-records} records exact per-order score gains ($\Delta S$) and matched token totals for the primary fused add--norm--quant, DepthwiseConv2D, and 4-bit weight matmul comparisons. Exact token totals are 93,381,406 ($P_0$) vs.\ 92,493,118 ($P_1$) on fused add--norm--quant, and 171,606,507 (rewrite $P_{2,\mathrm{root}}$) vs.\ 154,532,710 (inheritance $P_{2,\mathrm{inherit}}$) on DepthwiseConv2D replicate 2 (construction 2). On Depthwise, inheritance achieves strong 1.2--1.55$\times$ speedups on eight compute-heavy inputs while trading off slightly on twelve lightweight inputs, yielding unweighted latency geometric means of 0.998$\times$ across orders alongside the +0.60 benchmark score gain (\figrefsub{fig:policy-inputs}{b}). For the 500-version 4-bit weight matmul continuation, five interrupted actions lacked metered usage, so \figref{fig:horizon} plots kernel version on the horizontal axis.

\begin{table}[htbp]\centering
\caption{\textbf{Per-order score gains for primary main-text comparisons.} All three pairs pass with 5/5 positive trials in both ABBA timing orders.}
\label{tab:new-case-records}
{\datatable\begin{tabularx}{\linewidth}{L{.28\linewidth}|YY|Y}\toprule
\rowcolor{tblhead}\textbf{Comparison} & \textbf{Control arm} & \textbf{Variant arm} & \textbf{$\Delta S$ (Order I / II)}\\\midrule
Fused Add--Norm--Quant & Controller + $P_0$ & Controller + $P_1$ & $+4.298$ / $+4.235$\\
\rowcolor{tblstripe}DepthwiseConv2D & Rewrite ($P_{2,\mathrm{root}}$) & Inherit ($P_{2,\mathrm{inherit}}$) & $+0.595$ / $+0.599$\\
4-bit Weight Matmul & v183 incumbent & v278 breakthrough & $+0.417$ / $+0.415$\\\bottomrule
\end{tabularx}}
\end{table}

\section{Exact Acquisition Costs and Budget Selection}
\label{app:costs}

\subsection{Development Acquisition Costs and Amortization}
\label{app:costs-amortization}
QuantMatmul budget comparisons charge the full initial policy-learning cost upfront---writing $L = 15{,}506{,}235$ tokens for the 12 development searches and rule synthesis---plus all planning, reflection, generation, and failed-attempt tokens (counting cached input tokens once). Under total token ceiling $B$, each arm is evaluated on the latest accepted kernel $K$ produced at or before $B$, rebuilt and timed head-to-head on a dedicated AI accelerator.

\paragraph{QuantMatmul budget breakdowns (RQ1).}
Under matched token ceilings $B$, RSI-Kernel funds the following accepted endpoints after paying $L$ upfront:
\begin{list}{{\color{figureaccent}\raisebox{0.15ex}{$\scriptstyle\bullet$}}}{%
  \setlength{\topsep}{2.5pt}\setlength{\partopsep}{0pt}\setlength{\itemsep}{2pt}%
  \setlength{\parsep}{0pt}\setlength{\leftmargin}{1.15em}\setlength{\labelsep}{0.45em}\setlength{\labelwidth}{0.55em}}
\item \textbf{External ceilings:} against Persistent CLI (91.76M tokens) and Native \texttt{/goal} (95.01M tokens), RSI-Kernel funds candidates 35 (v29, 90.08M) and 36 (v36, 93.37M), rebuilt and verified head-to-head on dedicated AI accelerators.
\item \textbf{Within-controller policy ceilings:} charging full acquisition against $P_0$'s 25.79M and 65.69M ceilings selects candidate 6 (v5, 24.55M) and candidate 24 (v19, 65.65M).
\end{list}

\paragraph{Amortized acquisition across two deployments.}
The 12 development candidates require 43.54 verification minutes (output checks plus ABBA timing, excluding compilation and queueing). Amortizing $L$ across two independent QuantMatmul searches assigns 7.75M tokens and 21.77 verification minutes to each run (\tabref{tab:joint-budget}):
\begin{list}{{\color{figureaccent}\raisebox{0.15ex}{$\scriptstyle\bullet$}}}{%
  \setlength{\topsep}{2.5pt}\setlength{\partopsep}{0pt}\setlength{\itemsep}{2pt}%
  \setlength{\parsep}{0pt}\setlength{\leftmargin}{1.15em}\setlength{\labelsep}{0.45em}\setlength{\labelwidth}{0.55em}}
\item \textbf{First search:} beats both controls by candidate 3 (12.06M tokens, 33.99\,min; $+1.91/+1.89$ pts over Persistent CLI and $+2.23/+2.38$ over Native \texttt{/goal}, 5/5 wins) and reaches its full selected endpoint at 23.81M tokens (50.26\,min).
\item \textbf{Independent repeat:} clears both gates by candidate 4 (15.03M tokens, 34.10\,min) and finishes at 21.48M tokens (50.41\,min).
\item \textbf{External controls:} both amortized deployments spend far fewer tokens and less verification time than Persistent CLI (91.76M, 57.93\,min) or Native \texttt{/goal} (95.01M, 54.12\,min).
\end{list}

\paragraph{Sensitivity to outlier inputs.}
Across both independent QuantMatmul searches, the same three INT8 inputs ran 1.41--1.74$\times$ faster than both controls. Replacing RSI-Kernel timings with control timings on every possible pair of inputs ($\binom{20}{2} = 190$ pairs) preserves all acceptance margins, leaving minimum remaining gains of +0.98 and +0.96 points.

\subsection{Complete-Action Budget Selector}
\label{app:registered-endpoints}
For the registered 64-candidate studies (fused add--norm--quant and RQ3), each search enforces a 192M-token ceiling, 64-candidate limit, and 320-action guard (one candidate may span multiple planning, implementation, and reflection actions). Every metered model call is charged; a call crossing the ceiling cannot update the strict-budget endpoint. If a run encounters an unmetered interruption, its accountable endpoint is capped at the last fully metered boundary preceding that interruption.

\section{Per-Order Timing Records for RQ1}
\label{app:timing-records}
\tabref{tab:aligned-budgets}--\tabref{tab:policy-budgets} report exact token totals, per-order ABBA score gains ($\Delta S$), and paired win counts underlying the rounded main-text summary in \tabref{tab:rq1-method}.

\subsection{External Baseline Comparisons and Amortized Deployments}
\label{app:timing-external}
\tabref{tab:aligned-budgets} lists exact matched-ceiling comparisons charging full upfront policy acquisition against Persistent CLI and Native \texttt{/goal}, and \tabref{tab:joint-budget} records both independent QuantMatmul deployments under amortized acquisition.

\begin{table}[!htbp]\centering
\caption{\textbf{Exact per-order QuantMatmul comparison against external baselines.} Each block uses the baseline's exact spend as the common ceiling. RSI-Kernel charges the full 15.51M-token acquisition plus all search calls within the ceiling.}
\label{tab:aligned-budgets}
{\datatable\begin{tabularx}{\textwidth}{L{.25\textwidth}|YY||YY|YY}\toprule
\rowcolor{tblhead}\textbf{Method} & \multicolumn{2}{c||}{\textbf{Search cost}} & \multicolumn{2}{c|}{\textbf{Score gain $\uparrow$}} & \multicolumn{2}{c}{\textbf{Paired wins}}\\
\rowcolor{tblhead} & Tokens (M) & Candidates & Order I & Order II & Order I & Order II\\\midrule
\tblgroup{7}{Common ceiling: 91.76M tokens}
Persistent CLI & 91.76 & 15 & --- & --- & --- & ---\\
\rowcolor{tblours}\textbf{RSI-Kernel} & 90.08 & 35 & \textbf{+3.11} & \textbf{+2.90} & 5/5 & 5/5\\\midrule
\tblgroup{7}{Common ceiling: 95.01M tokens}
Native \texttt{/goal} & 95.01 & 13 & --- & --- & --- & ---\\
\rowcolor{tblours}\textbf{RSI-Kernel} & 93.37 & 36 & \textbf{+4.10} & \textbf{+4.04} & 5/5 & 5/5\\\bottomrule
\end{tabularx}}
\end{table}

\begin{table}[!htbp]\centering
\caption{\textbf{Two independent QuantMatmul searches with amortized acquisition.} Each deployment is charged half of the learning tokens (7.75M) and verification time (21.77\,min). Every order wins 5/5 paired trials.}
\label{tab:joint-budget}
{\datatable\begin{tabularx}{\textwidth}{L{.25\textwidth}|YY||YY|YY}\toprule
\rowcolor{tblhead}\textbf{Method / search} & \multicolumn{2}{c||}{\textbf{Resources used}} & \multicolumn{2}{c|}{\textbf{Gain vs.\ CLI $\uparrow$}} & \multicolumn{2}{c}{\textbf{Gain vs.\ \texttt{/goal} $\uparrow$}}\\
\rowcolor{tblhead} & Tokens (M) & Verify (min) & Order I & Order II & Order I & Order II\\\midrule
Persistent CLI & 91.76 & 57.93 & --- & --- & --- & ---\\
\rowcolor{tblstripe}Native \texttt{/goal} & 95.01 & 54.12 & --- & --- & --- & ---\\\midrule
\rowcolor{tblours}\textbf{RSI-Kernel: first} & 23.81 & 50.26 & \textbf{+3.04} & \textbf{+2.14} & \textbf{+2.89} & \textbf{+2.66}\\
\rowcolor{tblours}\textbf{RSI-Kernel: repeat} & 21.48 & 50.41 & \textbf{+2.15} & \textbf{+2.02} & \textbf{+2.16} & \textbf{+2.32}\\\bottomrule
\end{tabularx}}
\end{table}

\subsection{Within-Controller Policy Ablation Records}
\label{app:timing-policy}
\tabref{tab:policy-budgets} reports exact per-order score gains and paired wins comparing learned policy $P_1$ (charged full upfront acquisition) against unlearned $P_0$ under the fixed full controller.

\begin{table}[!htbp]\centering
\caption{\textbf{Exact per-order policy ablation under the full controller on QuantMatmul.} $P_0$ defines each block's token ceiling; $P_1$ pays full 15.51M-token acquisition upfront.}
\label{tab:policy-budgets}
{\datatable\begin{tabularx}{\textwidth}{L{.25\textwidth}|YY||YY|YY}\toprule
\rowcolor{tblhead}\textbf{Configuration} & \multicolumn{2}{c||}{\textbf{Search cost}} & \multicolumn{2}{c|}{\textbf{$P_1-P_0$ gain $\uparrow$}} & \multicolumn{2}{c}{\textbf{Paired wins}}\\
\rowcolor{tblhead} & Tokens (M) & Candidates & Order I & Order II & Order I & Order II\\\midrule
\tblgroup{7}{First search\quad Common ceiling: 25.79M tokens}
Controller + $P_0$ & 25.79 & 16 & --- & --- & --- & ---\\
\rowcolor{tblours}\textbf{Controller + $P_1$} & 24.55 & 6 & \textbf{+3.08} & \textbf{+3.07} & 5/5 & 5/5\\\midrule
\tblgroup{7}{Longer prefix\quad Common ceiling: 65.69M tokens}
Controller + $P_0$ & 65.69 & 32 & --- & --- & --- & ---\\
\rowcolor{tblours}\textbf{Controller + $P_1$} & 65.65 & 24 & \textbf{+0.61} & \textbf{+0.46} & 5/5 & 4/5\\\bottomrule
\end{tabularx}}
\end{table}

\section{Independent Rediscovery on QuantMatmul}
\label{app:repeated-searches}

\subsection{Convergent Panel Schedules Across Fresh Runs}
\label{app:repeated-schedules}
Across two independent 16-candidate QuantMatmul searches under frozen $P_1$, the first run assigns a worker a $64\times256$ output panel across seven inputs without per-token scaling (1.08--1.46$\times$ parent-relative speedup), while the second partitions each group into four $16\times256$ panels with per-row token scaling (1.14--1.18$\times$). Extending output ownership to the final partial row group preserved metadata reuse on inputs with unaligned panels.

\subsection{Crossed Policy Pairing Verification}
\label{app:repeated-crossed}
\begin{figure}[htbp]\centering
\includegraphics[width=.90\linewidth]{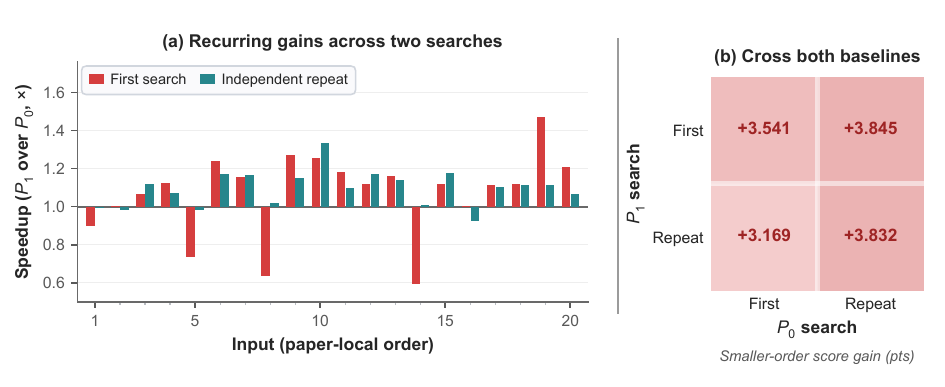}
\caption{\textbf{Independent 16-candidate QuantMatmul rediscovery under frozen $P_1$.} (a) Per-input latency speedups ($P_1$ over $P_0$) across two fresh search sessions; the same 14 inputs accelerate by at least 5\% in both runs. (b) Crossed $2\times2$ matrix comparing both $P_1$ kernels against both $P_0$ kernels (conservative smaller-order $\Delta S$; all four pairings pass).}
\label{fig:quant-crossed}
\end{figure}

Corresponding $P_1$ vs.\ $P_0$ pairs gain +3.54/+3.73 and +3.83/+4.21 points; crossing both $P_1$ kernels against both $P_0$ kernels preserves all four advantages with a minimum margin of +3.17 points, and 13 inputs exceed 5\% speedup in every pairing (\figref{fig:quant-crossed}).

\section{Hardware Mechanisms, Cross-Device Retests, and Backbones}
\label{app:routes}
This section records the exact per-input hardware effects behind RQ2's late breakthroughs, RQ1's controller ablation, cross-device reproducibility, and a three-backbone comparison.

\subsection{4-Bit Weight Matmul: Nibble-Plane Reconstruction and 500-Version Endpoint}
\label{fig:decoder-detail}
\paragraph{Early gather elimination (v16 $\rightarrow$ v56).}
After retaining v16 across 39 candidates (12 of 38 timed candidates improved the seven small-$M$ decoder shapes), v56 replaces indexed gathers with scale broadcast and strided nibble-plane interleaving while preserving the full-$K$ contraction. All seven inputs using the new decoder ran faster in both timing orders on both devices (\tabref{tab:q4-inputs}), with geometric-mean speedups of 1.40--1.44$\times$ across all four device--order combinations. Overall score gains were +1.39/+1.54 points on the search device (+1.42/+1.57 on routed inputs and $-0.03/-0.03$ on the other inputs) and +1.55/+1.52 on the second device (5/5 wins in each order).

\begin{table}[htbp]\centering
\caption{\textbf{Per-input speedup ranges for 4-bit weight matmul (v16 $\rightarrow$ v56) across two accelerators.} Each interval reports the smallest and largest parent/child latency ratios within a group for each device and timing order (I/II reverse the order). The two groups cover all 20 inputs.}
\label{tab:q4-inputs}
{\datatable\begin{tabularx}{\linewidth}{L{.22\linewidth}|c||YY|YY}\toprule
\rowcolor{tblhead}\textbf{Group} & \textbf{Inputs} & \multicolumn{2}{c|}{\textbf{Search Device}} & \multicolumn{2}{c}{\textbf{Second Device}}\\
\rowcolor{tblhead} & & Order I & Order II & Order I & Order II\\\midrule
\rowcolor{tblours}\textbf{New decoder} & 7 & 1.200--1.609 & 1.216--1.672 & 1.221--1.643 & 1.209--1.592\\
Other path & 13 & 0.970--1.023 & 0.975--1.003 & 0.963--1.030 & 0.977--1.020\\
\bottomrule\end{tabularx}}
\end{table}


\paragraph{Long-horizon endpoint (v64 $\rightarrow$ v500).}
Head-to-head retesting of v64 against v500 yields +9.55 and +10.83 benchmark points in orders I and II (mean +10.19, 5/5 wins each), corresponding to 2.42$\times$ and 2.60$\times$ 20-input geometric-mean speedups (\figref{fig:q4-late-inputs}).

\subsection{DepthwiseConv2D: Window Reuse and Row-Aligned Output}
\label{app:depthwise-routes}
\paragraph{64-candidate search (v39 and v58).}
Early whole-plane transfer accelerated 12 inputs, with geometric-mean speedups of 1.81$\times$ and 1.77$\times$ in timing orders I and II; the largest speedups were 4.04$\times$ and 3.97$\times$ on the same input. After a 24-candidate plateau, v39 grouped shifted windows and sped up all six affected FP16 inputs (1.16$\times$ geometric mean in each order), while v58 assigned whole channels across batches to speed up the affected FP32 input by 2.43$\times$ in both orders (\tabref{tab:depthwise-late}).

\paragraph{Independent 16-candidate repeat (v3 $\rightarrow$ v13).}
Following a nine-candidate plateau, v13 replaces short-row output gathers with row-aligned local storage and multirow DMA, gaining +1.96/+1.89 points on the search device and +1.86/+1.97 on a second device (14 routed inputs $\ge$5\% faster, 1.52--1.55$\times$ geomean; \tabref{tab:rq2-evidence}).

\begin{table}[htbp]\centering
\caption{\textbf{DepthwiseConv2D speedups by late kernel transition.} Each ratio compares the promoted kernel against its immediate parent. For the six-input group, endpoints give the smallest and largest per-input ratios.}
\label{tab:depthwise-late}
{\datatable\begin{tabularx}{\linewidth}{L{.18\linewidth}|L{.34\linewidth}|c||YY}\toprule
\rowcolor{tblhead}\textbf{Transition} & \textbf{Mechanism} & \textbf{Inputs} & \multicolumn{2}{c}{\textbf{Speed ratio $\uparrow$}}\\
\rowcolor{tblhead} & & & Order I & Order II\\\midrule
v14 $\to$ v39 & Grouped window transfer & 6 & 1.052--1.389 & 1.027--1.487\\
\rowcolor{tblstripe}v50 $\to$ v58 & Channel ownership & 1 & 2.431 & 2.433\\
\bottomrule\end{tabularx}}
\end{table}

\subsection{QuantMatmul: From Grouped Handoff to Partial Tiles}
\label{app:longquant}\label{sec:longquant}
Four promoted structural edits anchor the QuantMatmul trajectory across budget regimes:
\begin{list}{{\color{figureaccent}\raisebox{0.15ex}{$\scriptstyle\bullet$}}}{%
  \setlength{\topsep}{2.5pt}\setlength{\partopsep}{0pt}\setlength{\itemsep}{2pt}%
  \setlength{\parsep}{0pt}\setlength{\leftmargin}{1.15em}\setlength{\labelsep}{0.45em}\setlength{\labelwidth}{0.55em}}
\item \textbf{v14 (grouped handoff):} groups handoffs between the contraction and epilogue stages.
\item \textbf{v19 (tail-shape slots; 66M policy ceiling):} adds padded private output slots covering three tail shapes, reaching 2.19$\times$ and 2.32$\times$ speedups on one of the tail-shape inputs.
\item \textbf{v29 (per-tile publication; 92M CLI ceiling):} publishes tiles individually with credit collection across seven streaming shapes (1.09/1.07$\times$ geomean).
\item \textbf{v36 (right-operand packing; 95M \texttt{/goal} ceiling):} packs the right operand into contiguous 256-column panels, yielding 1.79$\times$ and 1.82$\times$ speedups on one of the evaluated inputs.
\end{list}
On the second device, v36 gained +0.77/+1.00 points overall and sped up the same input by 1.79/1.78$\times$, while v38's single-row contraction split gained +0.56/+0.29 points (5/5 wins).

\subsection{Cross-Device Reproducibility}
\tabref{tab:cross} rebuilds seven representative parent--child transitions across four operators on a second AI accelerator. Every pair reproduces its aggregate gain with 5/5 paired wins in both orders.

\begin{table}[htbp]\centering
\caption{\textbf{Parent--child transitions reproduced on a second accelerator.} Score gains ($\Delta S$) are in benchmark points (orders I / II); all second-device orders win 5/5.}
\label{tab:cross}{\datatable\begin{tabularx}{\linewidth}{L{.24\linewidth}|c||YY|YY}
\toprule
\rowcolor{tblhead}\textbf{Operator} & \textbf{Transition} & \multicolumn{2}{c|}{\textbf{Child $-$ parent (pts)}} & \multicolumn{2}{c}{\textbf{Inputs (both devices)}}\\
\rowcolor{tblhead} & & \thcell{Search Device\\(Order I / II)} & \thcell{Second Device\\(Order I / II)} & Faster & Slower\\
\midrule
Conv2D & v0$\to$v10 & $+0.42\,/\,+0.52$ & $+0.38\,/\,+0.52$ & 6 & 0 \\
\rowcolor{tblstripe}Quantized SwiGLU & v3$\to$v15 & $+0.70\,/\,+0.81$ & $+0.92\,/\,+0.70$ & 4 & 0 \\
Quantized SwiGLU & v15$\to$v16 & $+1.46\,/\,+1.28$ & $+1.41\,/\,+1.42$ & 3 & 0 \\
\rowcolor{tblstripe}4-bit Weight Matmul & v16$\to$v56 & $+1.39\,/\,+1.54$ & $+1.55\,/\,+1.52$ & 7 & 0 \\
QuantMatmul & v4$\to$v14 & $+1.39\,/\,+1.71$ & $+1.22\,/\,+0.76$ & 4 & 1 \\
\rowcolor{tblstripe}QuantMatmul & v14$\to$v19 & $+0.74\,/\,+1.07$ & $+1.14\,/\,+0.60$ & 4 & 0 \\
QuantMatmul & v19$\to$v29 & $+1.08\,/\,+0.70$ & $+0.80\,/\,+1.27$ & 7 & 0 \\
\bottomrule
\end{tabularx}
}\end{table}

\subsection{Fused Quantized SwiGLU: Controller Ablation Details}
\label{app:dequant-controller}
\begin{figure}[htbp]\centering
\includegraphics[width=.86\linewidth]{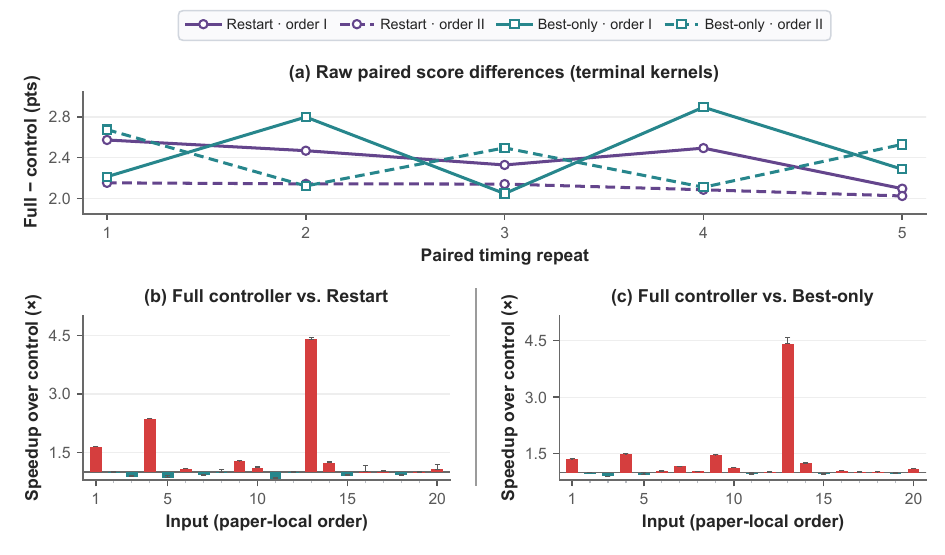}
\caption{\textbf{Terminal hardware verification for the fused quantized SwiGLU controller ablation.} (a) Five raw paired score differences ($\Delta S$) per timing order. (b,c) Per-input latency speedups of Full controller against Restart and Best-only across all 20 shapes (cf.\ \figrefsub{fig:mechanisms}{c}).}
\label{fig:dequantsup}
\end{figure}

Under fixed $P_0$ and 16 candidates, the full controller gains +2.39/+2.12 points over Restart and +2.51/+2.39 over Best-only via late row-maxima reduction (v15) and batched row finalization (v16). \figref{fig:dequantsup} shows the raw per-trial paired score readings and 20-input speedups.

\subsection{GroupedMatmul Across Three Backbones}
\label{app:backbone}
\begin{figure}[htbp]\centering
\includegraphics[width=.85\linewidth]{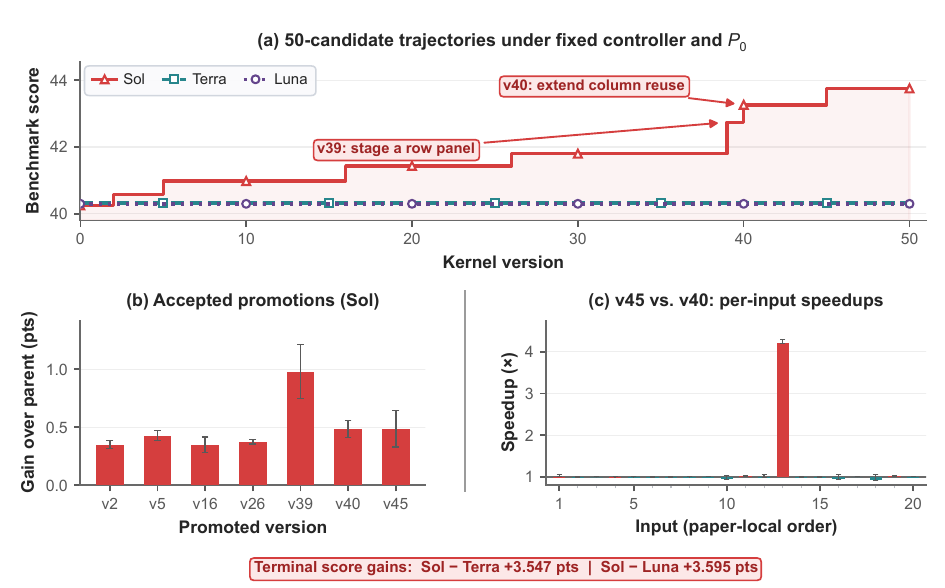}
\caption{\textbf{GroupedMatmul across three backbones (50 candidates, fixed full controller and $P_0$).} (a) Retained-kernel score trajectories. (b) Sol's parent-relative promotion gains ($\Delta S$) across timing orders. (c) Per-input latency speedups of v45 vs.\ v40 across all 20 shapes.}
\label{fig:grouped-supp}
\end{figure}

Fixing the full controller, $P_0$, high effort, and a 50-candidate horizon on GroupedMatmul, we compare GPT-6.1 Sol, GPT-6.1 Terra, and GPT-6 Luna (\figref{fig:grouped-supp}). Sol promotes seven kernels and leads Terra and Luna by +3.61/+3.49 and +3.65/+3.54 points (both controls retain the same baseline kernel). Key gains come from staging a 128-row input panel across adjacent output-column blocks (v39, +1.21/+0.75 pts) and extending reuse across every output column of the row job (v40, +0.56/+0.41 pts).

\section{Shared-Plateau Intervention Details}
\label{app:fork}

\subsection{Shared Fork Protocol and Rule-Guided Promotions}
\label{app:fork-protocol}
The QuantMatmul plateau intervention branches from the stalled incumbent (retained after v10). Both branches receive eight factual observations from mechanism evidence $M$ and pay the 70,183-token diagnosis cost; the rule-guided branch additionally receives explicit rules targeting notification granularity and metadata lifetime. \tabref{tab:quant-decisions} traces the three resulting rule-guided promotions from bottleneck observation through implementation and paired verification.

\begin{table}[htbp]\centering
\caption{\textbf{Shared-plateau QuantMatmul intervention: from bottleneck diagnosis to three promotions.} Both branches receive the same eight observations at the stalled v10 kernel and pay the 70K-token diagnosis. Headers show the rule-guided candidate and shared cumulative token checkpoint; $\Delta S$ reports the mean paired gain over facts-only continuation at that budget (per-order readings in \tabref{tab:fork-window}).}
\label{tab:quant-decisions}
{\datatable
\begin{tabularx}{\textwidth}{>{\bfseries}L{.16\textwidth}|>{\raggedright\arraybackslash}X}\toprule
\rowcolor{tblhead}\multicolumn{2}{p{\dimexpr\textwidth-2\tabcolsep\relax}}{\strut\textbf{Candidate 1\quad Release consumers per completed tile}\hfill\textbf{1.2M tokens}}\\
Observation & Six consecutive candidates stall at v10: the producer publishes a full tile group before epilogue consumers finish.\\
\rowcolor{tblstripe}Decision & Notification-granularity rule varies publication granularity while holding contraction geometry and epilogue arithmetic fixed.\\
Implementation & Publish each completed output tile from the existing write-once INT32 buffer to its assigned epilogue workers, preserving the full-$K$ contraction.\\
\rowcolor{tblours}Outcome & All 5 routed inputs accelerate over v10 ($\ge$1.09$\times$ geomean). Mean gain vs.\ facts-only ($\Delta S$): \textbf{+0.78 points} (5/5 wins in both orders; 4.2\,min verification).\\\midrule
\rowcolor{tblhead}\multicolumn{2}{p{\dimexpr\textwidth-2\tabcolsep\relax}}{\strut\textbf{Candidate 2\quad Keep channel scales across row subtiles}\hfill\textbf{2.3M tokens}}\\
Observation & With per-tile notification accepted, an affine branch still reloads the channel-scale panel for each row subtile.\\
\rowcolor{tblstripe}Decision & Metadata-lifetime rule extends one metadata lifetime while holding arithmetic and other streams unchanged.\\
Implementation & Load the channel-scale panel once per epilogue worker per output tile and reuse it across row subtiles in existing buffers.\\
\rowcolor{tblours}Outcome & Mean gain vs.\ facts-only at the 2.3M checkpoint ($\Delta S$): \textbf{+1.72 points} (5/5 wins in both orders).\\\midrule
\rowcolor{tblhead}\multicolumn{2}{p{\dimexpr\textwidth-2\tabcolsep\relax}}{\strut\textbf{Candidate 5\quad Apply the same residency rule to bias}\hfill\textbf{5.6M tokens}}\\
Observation & With scale residency accepted, the bias path still reloads and converts its INT32 panel across row subtiles.\\
\rowcolor{tblstripe}Decision & Generalize the verified scale-residency edit to the bias panel while preserving bias-before-scale ordering.\\
Implementation & Keep the converted 256-element bias panel resident in on-chip scratch while retaining contraction, scale residency, and notification.\\
\rowcolor{tblours}Outcome & Mean gain vs.\ facts-only at the 5.6M checkpoint ($\Delta S$): \textbf{+1.57 points} (5/5 wins in both orders).\\\bottomrule
\end{tabularx}}
\end{table}

\subsection{Matched-Budget Discovery Speed and Per-Order Gains}
\label{app:fork-budget}
\tabref{tab:fork-window} records exact per-order gains ($\Delta S$) against the facts-only baseline at matched token checkpoints. The first valid schedule appears at 1.23M tokens (4.15 verification min), compared with 7.48M tokens (24.71\,min, 6 candidates) for facts-only continuation.

\begin{table}[htbp]\centering
\caption{\textbf{Per-order gains for the three rule-guided QuantMatmul plateau discoveries.} Budgets include the shared 70K-token diagnosis. Each gain compares the rule-guided branch against the facts-only kernel available at the same token checkpoint.}
\label{tab:fork-window}
{\datatable\begin{tabularx}{\linewidth}{L{.30\linewidth}|Y||YY|Y}\toprule
\rowcolor{tblhead}\textbf{Change} & \textbf{Budget (M)} & \multicolumn{2}{c|}{\textbf{Score gain $\uparrow$}} & \textbf{Paired wins}\\
\rowcolor{tblhead} & & Order I & Order II & I / II\\\midrule
Per-tile notification & 1.23 & +1.11 & +0.44 & 5/5, 5/5\\
\rowcolor{tblstripe}Resident scale panel & 2.33 & +1.96 & +1.48 & 5/5, 5/5\\
Resident bias panel & 5.63 & +1.66 & +1.49 & 5/5, 5/5\\
\bottomrule\end{tabularx}}
\end{table}

\section{Successor Construction and Multi-Replicate Evaluation}
\label{app:successor}
RQ3 constructs two independent successor pairs from frozen $P_0$, $P_1$, and a shared 16-candidate QuantMatmul feedback package collected under $P_1$ (writing $F = 32{,}072{,}196$ tokens for this shared feedback cost). Writing $U^{(r)}$ for replicate $r \in \{1, 2\}$ of the outer updater applied to the shared QuantMatmul mechanism memory and execution trace $(M_1, D_1)$, each replicate produces an inherited successor $P_{2,\mathrm{inherit}}^{(r)} = U^{(r)}(P_1, M_1, D_1)$ and a root-rewritten successor $P_{2,\mathrm{root}}^{(r)} = U^{(r)}(P_0, M_1, D_1)$. Each updater call runs in a fresh tool-free session with identical model, prompt schema, feedback, memory, and 4M-token budget, varying only the starting policy.

\subsection{Construction Costs and Serialization Contract}
\label{app:successor-contract}
All four successors satisfy identical byte bounds (24,000 bytes rule text; 26,000 bytes serialized) and are frozen before held-out deployment. \tabref{tab:successor-acquisition} records exact update and total acquisition tokens.

\begin{table}[!ht]\centering
\caption{\textbf{Exact acquisition costs of the four frozen successor policies.} Each successor charges $L=15{,}506{,}235$ initial learning tokens, $F=32{,}072{,}196$ QuantMatmul feedback tokens, and its own update call.}
\label{tab:successor-acquisition}
{\datatable\begin{tabularx}{\linewidth}{c|L{.31\linewidth}|YY}\toprule
\rowcolor{tblhead}\textbf{Replicate} & \textbf{Starting policy} & \textbf{Update tokens} & \textbf{Total acquisition tokens}\\\midrule
1 & Inherit $P_1$ ($P_{2,\mathrm{inherit}}^{(1)}$) & 169,193 & 47,747,624\\
\rowcolor{tblstripe}1 & Rewrite $P_0$ ($P_{2,\mathrm{root}}^{(1)}$) & 163,715 & 47,742,146\\
2 & Inherit $P_1$ ($P_{2,\mathrm{inherit}}^{(2)}$) & 169,901 & 47,748,332\\
\rowcolor{tblstripe}2 & Rewrite $P_0$ ($P_{2,\mathrm{root}}^{(2)}$) & 163,336 & 47,741,767\\\bottomrule
\end{tabularx}}
\end{table}

\subsection{Complete Multi-Replicate Matrix on Held-Out Tasks}
\label{app:successor-evaluation}
\paragraph{Cross-task replicate summary.}
Both construction pairs are evaluated on held-out DepthwiseConv2D and fused quantized SwiGLU (\tabref{tab:successor-matrix}), measuring inheritance gain $\Delta_{\mathrm{inherit}}$ (reported as $\Delta S = S(P_{2,\mathrm{inherit}}) - S(P_{2,\mathrm{root}})$ across all four task--replicate cells):
\begin{list}{{\color{figureaccent}\raisebox{0.15ex}{$\scriptstyle\bullet$}}}{%
  \setlength{\topsep}{2.5pt}\setlength{\partopsep}{0pt}\setlength{\itemsep}{2pt}%
  \setlength{\parsep}{0pt}\setlength{\leftmargin}{1.15em}\setlength{\labelsep}{0.45em}\setlength{\labelwidth}{0.55em}}
\item \textbf{Replicate 2 (positive on both operators):} yields $+0.60$ points on DepthwiseConv2D (complete 64-candidate logs) and $+1.19$ points on fused quantized SwiGLU (truncated at candidate 26 for inheritance).
\item \textbf{Replicate 1 (negative variance):} exhibits $-4.26$ points on DepthwiseConv2D (truncated) and $-5.28$ points on fused quantized SwiGLU (complete 64-candidate logs), underscoring the run-to-run variance noted in \secref{sec:conclusion}.
\end{list}

\begin{table}[htbp]\centering
\caption{\textbf{Complete multi-replicate successor matrix across both held-out tasks.} I and R denote parent inheritance ($P_1 \rightarrow P_2$) and root rewriting ($P_0 \rightarrow P_2$). $\Delta S$ reports mean benchmark score difference (I minus R). Complete rows have exact token logs through all 64 candidates; truncated rows stop at the last fully accounted boundary preceding a metering interruption.}
\label{tab:successor-matrix}
{\datatable\begin{tabularx}{\linewidth}{L{.25\linewidth}|Y|YY|Y|L{.17\linewidth}}\toprule
\rowcolor{tblhead}\textbf{Task / replicate} & \thcell{\textbf{Accounted}\\\textbf{cand.\ I / R}} & \multicolumn{2}{c|}{\textbf{Tokens (M)}} & $\Delta S$ & \textbf{Cost log}\\
\rowcolor{tblhead} & & I & R & & \\\midrule
DepthwiseConv2D / 1 & 20 / 18 & 85.7 & 72.0 & $-4.26$ & Truncated\\
\rowcolor{tblours}\textbf{DepthwiseConv2D / 2} & \textbf{64 / 64} & \textbf{154.5} & \textbf{171.6} & \textbf{+0.60} & \textbf{Complete}\\
Quantized SwiGLU / 1 & 64 / 64 & 159.3 & 171.3 & $-5.28$ & Complete\\
\rowcolor{tblstripe}Quantized SwiGLU / 2 & 26 / 64 & 83.2 & 144.2 & $+1.19$ & Truncated\\
\bottomrule\end{tabularx}}
\end{table}

\paragraph{DepthwiseConv2D replicate 2 endpoints.}
\tabref{tab:successor-endpoints} records the exact endpoints for DepthwiseConv2D replicate 2 alongside the concurrent frozen-$P_1$ deployment. Because both $P_2$ arms complete all 64 candidates with exact cost logs, they support the controlled $\Delta_{\mathrm{inherit}}$ evaluation in \secref{sec:inheritance}; the concurrent frozen-$P_1$ arm hit a metering interruption after candidate 23 (58.8M tokens) and is kept here as a reference record.

\begin{table}[htbp]\centering
\caption{\textbf{Accounted endpoints for DepthwiseConv2D replicate 2.} All three runs generated 64 candidates; tokens include applicable acquisition costs.}
\label{tab:successor-endpoints}
{\datatable\begin{tabularx}{\linewidth}{L{.46\linewidth}|Y|Y}\toprule
\rowcolor{tblhead}\textbf{Policy arm} & \textbf{Accounted cand.} & \textbf{Tokens (M)}\\\midrule
Frozen $P_1$ & 23 & 58.8\\
\rowcolor{tblstripe}Rewrite from $P_0$ ($P_{2,\mathrm{root}}$) & 64 & 171.6\\
\rowcolor{tblours}\textbf{Inherit from $P_1$ ($P_{2,\mathrm{inherit}}$)} & \textbf{64} & \textbf{154.5}\\\bottomrule
\end{tabularx}}
\end{table}

\section{KDA Kernel Workloads, Optimization Lineage, and Numerical Validation}
\label{app:kda}
This appendix records the kernel evaluation scopes, optimization lineage, diagnostic filtering, and numerical accuracy validation behind \secref{sec:kda-case}.

\subsection{Evaluation Workloads and Timing Scopes}
\label{app:kda-workloads}
\paragraph{Kernel workloads.}
All KDA kernel measurements run on the target AI accelerator across three progressive operator scopes: (1) a standalone single-request prefix-resume operator, (2) per-layer KDA core refinement on captured multi-head real-workload inputs, and (3) full-model KDA core replay on captured prefix-resume inputs that reuse a long cached prefix and process multi-thousand-token resume blocks across batch sizes 1--16.

\paragraph{Timing scopes.}
We measure kernel gains across three nested operator scopes:
\begin{list}{{\color{figureaccent}\raisebox{0.15ex}{$\scriptstyle\bullet$}}}{%
  \setlength{\topsep}{2.5pt}\setlength{\partopsep}{0pt}\setlength{\itemsep}{2pt}%
  \setlength{\parsep}{0pt}\setlength{\leftmargin}{1.15em}\setlength{\labelsep}{0.45em}\setlength{\labelwidth}{0.55em}}
\item \textbf{Stage profiling:} isolates coefficient construction, solving, or summarization inside the kernel.
\item \textbf{Operator timing:} measures standalone KDA operator execution on a prefix-resume input.
\item \textbf{Core replay:} accumulates all model KDA core layers on captured real-workload inputs (\tabref{tab:kda-latencies}).
\end{list}

\begin{table}[!ht]
\centering
\caption{\textbf{Full-model KDA core replay latencies across batch sizes.} Baseline vs.\ final optimized KDA kernel library.}
\label{tab:kda-latencies}
{\datatable
\begin{tabularx}{\columnwidth}{c|YY|Y|Y}
\toprule
\rowcolor{tblhead}\textbf{Batch} & \thcell{\textbf{Baseline}\\\textbf{(ms)}} & \thcell{\textbf{Final}\\\textbf{(ms)}} & \thcell{\textbf{Saved}\\\textbf{(ms)}} & \textbf{Speedup}\\
\midrule
1 & 51.97 & 36.76 & 15.21 & $1.41\times$\\
\rowcolor{tblstripe}2 & 84.14 & 58.06 & 26.08 & $1.45\times$\\
4 & 171.96 & 118.90 & 53.06 & $1.45\times$\\
\rowcolor{tblstripe}8 & 318.99 & 212.87 & 106.12 & $1.50\times$\\
16 & 632.12 & 419.79 & \textbf{212.33} & \textbf{1.51$\times$}\\
\bottomrule
\end{tabularx}}
\end{table}

Across batch sizes 1--16, full-model KDA core replay speedup increases monotonically from 1.41$\times$ ($-$29.3\%, 15.21\,ms saved) at batch 1 to 1.51$\times$ ($-$33.6\%, 212.33\,ms saved) at batch 16 (\tabref{tab:kda-latencies}).

\subsection{Optimization Lineage and Path Selection}
\label{app:kda-lineage}
\paragraph{Retained optimization sequence.}
Across standalone operator development, per-layer real-workload refinement, and full-model core optimization (\tabref{tab:kda-transitions}, matching the stage labels in \figref{fig:kda-process}):
\begin{list}{{\color{figureaccent}\raisebox{0.15ex}{$\scriptstyle\bullet$}}}{%
  \setlength{\topsep}{2.5pt}\setlength{\partopsep}{0pt}\setlength{\itemsep}{2pt}%
  \setlength{\parsep}{0pt}\setlength{\leftmargin}{1.15em}\setlength{\labelsep}{0.45em}\setlength{\labelwidth}{0.55em}}
\item \textbf{Standalone operator development:} advancing from the initial baseline through R16 cuts prefix-resume operator latency from 1.466 to 0.961\,ms (1.53$\times$, and 1.54$\times$ on cold input), whereas sibling R15 retained two summary passes ($260.5 \rightarrow 262.1\,\mu$s) and was archived.
\item \textbf{Per-layer real-workload refinement:} starting from the per-layer baseline, five retained edits add vectorized diagonal writes (\emph{Diag.}), strict lower-triangular reductions (\emph{Tri.}), head rotation (\emph{Rotate}), early first-block dot product (\emph{DOT}), and masked-column removal (\emph{Mask}), reducing full-model KDA core latency on single-request long-context inputs from 167.7 to 129.1\,ms.
\item \textbf{Full-model KDA core optimization:} subsequent full-model kernel stages add live block solving (\emph{Solve}), on-chip operand reuse (\emph{Reuse}), and merged key/value projections (\emph{W/U}).
\end{list}

\paragraph{Dynamic path selection and intra-device context parallelism.}
The final kernel selects dynamically between block forward substitution and a matrix-series solve by norm, merges W/U products on the stable path, and enables segmented recurrence for single-request workloads. Batch-16 multi-request workloads take the multi-request state path, while an ablation of intra-device context parallelism at batch 1 saves 137.1\,ms of KDA core latency on cold long-context inputs ($1{,}186.8 \rightarrow 1{,}049.7$\,ms) and 1.9\,ms on prefix-resume inputs ($38.4 \rightarrow 36.5$\,ms).

\subsection{Diagnostic Evidence and Filtered Candidates}
\label{app:kda-diagnostics}
\paragraph{Real-input branch skew and replay diagnostics.}
Captured multi-head inputs enter stable forward substitution in 52,961/68,880 head--chunk instances (76.9\%), versus 0/1,640 on same-shape synthetic inputs. Replay diagnostics show precomputed-solution substitution cuts batch-16 solve latency from 279.7 to 169.3\,ms (full KDA core $509.1 \rightarrow 398.7$\,ms), whereas replaying first dot-product operands saves just 0.02\,ms---directly motivating live block-solve decomposition (full KDA core $507.8 \rightarrow 429.0$\,ms).

\paragraph{Archived candidate edits.}
End-to-end kernel profiling also filters out plausible edits that fail at the complete-operator boundary:
\begin{list}{{\color{figureaccent}\raisebox{0.15ex}{$\scriptstyle\bullet$}}}{%
  \setlength{\topsep}{2.5pt}\setlength{\partopsep}{0pt}\setlength{\itemsep}{2pt}%
  \setlength{\parsep}{0pt}\setlength{\leftmargin}{1.15em}\setlength{\labelsep}{0.45em}\setlength{\labelwidth}{0.55em}}
\item \textbf{Single-regime gain (R2):} achieves 1.36$\times$ geomean speedup across standalone development shapes but 1.00$\times$ on real multi-head shapes (with a 3.9\% regression on cold single-request input).
\item \textbf{Instruction reduction without memory relief (R13):} eliminates 91.8\% of coefficient-preparation instructions yet slightly increases stage latency ($389.3 \rightarrow 393.5\,\mu$s) because data movement dominates.
\item \textbf{Suboptimal split fusion (split zero-skipping W/U):} saves 2.6\,ms over its split control but loses to whole-block merged W/U (420.4 vs.\ 419.4\,ms).
\item \textbf{Accuracy-violating approximation (archived sparse-state variant):} gains 1.16$\times$ on real-workload shapes at an unacceptable 25.6\% relative L2 error under slow decay.
\end{list}

\subsection{Numerical Accuracy and Verification}
\label{app:kda-numerics}
Versions R2 and R11 alter FP32 accumulation order while preserving mathematical equivalence: after incorporating all per-layer optimizations, the accumulated KDA kernel achieves a bitwise-identical convolution cache, $2.25\times10^{-5}$ relative output L2 error, and $1.11\times10^{-6}$ FP32-state error against the baseline kernel. The live block solver passes 12 FP64 and 18 Graph verification checks, and the final merged W/U kernel passes 12 FP64 and 9 Graph/eager checks while matching its immediate parent bitwise across all layers.

\begin{table}[!ht]
\centering
\caption{\textbf{Nine retained KDA kernel optimizations across evaluation stages.} Optimization labels match the stage ticks in \figref{fig:kda-process}(a)--(c); each paired latency compares the retained kernel against its immediate measured parent within the same timing scope.}
\label{tab:kda-transitions}
{\datatable
\begin{tabularx}{\textwidth}{L{.21\textwidth}|>{\raggedright\arraybackslash}X|c|L{.27\textwidth}}
\toprule
\rowcolor{tblhead}\textbf{Optimization} & \textbf{Implementation Change} & \thcell{\textbf{Paired Latency}\\\textbf{(ms)}} & \textbf{Diagnostic Evidence}\\
\midrule
\tblgroup{4}{Stage 1: Standalone operator (single prefix-resume request)}
FP32 accum.\ solve (R11) & Keep five iterative solve steps in FP32 accumulators; overlap coeff.\ prep & $1.112\rightarrow1.059$ & Solve stage: $416.9\rightarrow368.7\,\mu$s\\
\rowcolor{tblstripe}
Direct summary (R12) & Write summary directly to consumer; drop staging copy \& sync & $1.065\rightarrow1.036$ & Summary stage: $298.0\rightarrow276.0\,\mu$s\\
Interleaved loop (R16) & Interleave transition/offset passes and share operands in one loop & $1.016\rightarrow0.964$ & Summary stage: $260.5\rightarrow204.5\,\mu$s\\
\midrule
\tblgroup{4}{Stage 2: Per-layer KDA core (captured real multi-head inputs)}
Strict lower-tri.\ (Tri.) & Restrict row reductions to strict lower triangle with identical order & $3.51\rightarrow3.26$ & Block products: $4{,}096\rightarrow2{,}016$\\
\rowcolor{tblstripe}
Head rotation (Rotate) & Rotate head assignments across waves to balance slow tasks & $3.21\rightarrow3.12$ & Busiest-group median: $69\rightarrow54.5$\\
Early first DOT (DOT) & Launch first dot product at block readiness to hide preparation latency & $3.19\rightarrow3.16$ & Overlap $0\rightarrow49\,\mu$s; wait $187\rightarrow142\,\mu$s\\
\midrule
\tblgroup{4}{Stage 3: Full-model KDA core replay (batch 16)}
Block solve (Solve) & Split 64-row solve into two $32\times32$ inverses + block-matrix correction & $507.8\rightarrow429.0$ & Precomputed-solve replay isolates solve\\
\rowcolor{tblstripe}
Operand reuse (Reuse) & Reuse triangular operand \& norm on chip; specialize writes & $429.1\rightarrow421.5$ & Coeff./solve: $200.9\rightarrow193.1$\,ms\\
Merged W/U (W/U) & Fuse trailing key/value (W/U) projections on chip & $421.7\rightarrow419.5$ & 12/12 faster; bitwise identical\\
\bottomrule
\end{tabularx}}
\end{table}

\end{document}